\pdfoutput=1
\documentclass[10pt,twocolumn,a4paper]{article}
\usepackage[a4paper,top=20mm,bottom=22mm,left=16mm,right=16mm,columnsep=6mm]{geometry}
\usepackage[T1]{fontenc}
\usepackage{newtxtext,newtxmath}
\usepackage{microtype}
\usepackage{graphicx}
\usepackage{amsmath}
\usepackage{booktabs,longtable,array,rotating,pdfpages}
\usepackage{xcolor}
\usepackage[numbers,square,sort&compress]{natbib}
\usepackage[small,bf,compact]{titlesec}
\usepackage[font=footnotesize,labelfont=bf,labelsep=period,skip=4pt]{caption}
\usepackage{fancyhdr}
\usepackage{etoolbox}
\usepackage{icomma}
\definecolor{linkblue}{RGB}{0,72,140}
\usepackage[colorlinks,linkcolor=linkblue,citecolor=linkblue,urlcolor=linkblue]{hyperref}
\usepackage{xurl}

\let\origcite\cite
\renewcommand{\cite}[1]{\unskip~\origcite{#1}}
\titlespacing*{\section}{0pt}{8pt plus 2pt}{3pt}
\titlespacing*{\subsection}{0pt}{6pt plus 2pt}{2pt}
\titlespacing*{\paragraph}{0pt}{3pt}{0.6em}
\fancypagestyle{plain}{\fancyhf{}\fancyfoot[C]{\footnotesize\thepage}}

\makeatletter
\patchcmd{\NAT@citexnum}{--\NAT@penalty}{-\NAT@penalty}{}{\PackageWarning{main}{natbib range dash not patched}}
\gdef\nodashbib{\def\bibinfo##1##2{\ifstrequal{##1}{pages}{\nd@pages##2--\nd@stop}{##2}}}
\gdef\nd@pages#1--#2\nd@stop{#1\ifx\relax#2\relax\else-\nd@strip#2\nd@stop\fi}
\gdef\nd@strip#1--\nd@stop{#1}
\makeatother

\newcommand{\aff}[1]{$^{\mathrm{#1}}$}
\makeatletter
\def\@maketitle{\begin{center}
{\Large\bfseries Tomographic supervision expands what models learn from chest radiographs\par}
\vspace{4mm}
{\normalsize Hanbin Ko\aff{1,2}, Sung Hye Kong\aff{3,4}, Gyeonghyun Cho\aff{1,2}, Yisak Kim\aff{5}, Changi Kim\aff{1,2}, Jin Hwan Kim\aff{6}, Dongheon Lee\aff{5,7} and Chang Min Park\aff{5,7,*}\par}
\vspace{2mm}
{\footnotesize\itshape
\aff{1}Interdisciplinary Program in Bioengineering, Seoul National University Graduate School, Seoul, Republic of Korea\\
\aff{2}Integrated Major in Innovative Medical Science, Seoul National University Graduate School, Seoul, Republic of Korea\\
\aff{3}Department of Internal Medicine, Seoul National University College of Medicine, Seoul, Republic of Korea\\
\aff{4}Department of Internal Medicine, Seoul National University Bundang Hospital, Seongnam, Republic of Korea\\
\aff{5}Department of Radiology, Seoul National University Hospital, Seoul National University College of Medicine, Seoul, Republic of Korea\\
\aff{6}Department of Radiology, Chungnam National University College of Medicine, Daejeon, Republic of Korea\\
\aff{7}Institute of Medical and Biological Engineering, Seoul National University Medical Research Center, Seoul, Republic of Korea\\[1mm]
\upshape\aff{*}Corresponding author: \href{mailto:morphius@snu.ac.kr}{morphius@snu.ac.kr}\par}
\end{center}}
\makeatother

\begin{document}
\twocolumn[
\begin{@twocolumnfalse}
\maketitle
\thispagestyle{plain}
\vspace{-2mm}
\begin{center}
\begin{minipage}{0.88\textwidth}
\small
\noindent\textbf{Abstract.} Radiographs can contain findings that their reports omit. Yet chest-radiograph models typically learn from, and are tested against, radiologists' readings. Here we use same-patient computed tomography (CT) as a teacher during training only. We trained LUCAS on 167,427 real radiographs paired within 1 day with CT volumes and reports, changing only the supervision (same radiographs, network and training); deployment needs only the radiograph. Prediction rules fitted at one hospital were applied unchanged in seven external cohorts in two countries, against pathology, calcium scores, densitometry and recorded follow-up events. LUCAS-Tri, supervised by CT volumes and reports, significantly outperformed a radiograph-report-supervised model on all 15 lung, cardiovascular and skeletal comparisons and improved the pooled concordance index for lung cancer risk by 0.050 (95\% confidence interval 0.040 to 0.060). With 16,777 pairs, it ranked above a model trained on 1.34 million radiographs on all 15, significantly on 13. With all pairs, it ranked above whichever of six public foundation models was strongest in each comparison, on all 15, significantly on 13.
\end{minipage}
\end{center}

\vspace{5mm}
\end{@twocolumnfalse}
]

\section{Introduction}\label{sec:intro}

Clinicians record their reading of a medical image in a written report, and such reports can teach artificial intelligence to interpret images\cite{zhang2022convirt,tiu2022chexzero}. By matching each image to its own report, a network learns without manual labels to associate terms such as `nodule' or `effusion' with the image patterns they denote\cite{zhang2022convirt,tiu2022chexzero}. Report-supervised foundation models, which recognise a wide range of findings with few or no task-specific labels, have been developed for both radiographs\cite{tiu2022chexzero,ma2025ark,lin2026transparent,sellergren2026medsiglip} and computed tomography (CT)\cite{zhang2026radar,blankemeier2026merlin}. In CT, which depicts anatomy without superimposition, report-supervised models approach specialist performance\cite{zhang2026radar} across many diagnostic tasks\cite{blankemeier2026merlin}.

The chest radiograph is a low-cost first-line examination, and its reader can miss findings or leave visible findings out of the report. A radiograph projects the three-dimensional (3D) chest onto a two-dimensional image, where overlapping structures can hide abnormalities such as small or faint lung nodules\cite{tarnoki2024lung}. Readers missed 19\% of lung cancers presenting as nodules, with superimposed structures in 71\% of missed and 2\% of detected cancers\cite{quekel1999miss}. Radiologists reported about half of the moderate-to-severe vertebral fractures visible on chest radiographs of older emergency patients\cite{kim2004underreporting}. Yet radiograph models are trained and tested against readers' interpretations of the radiographs themselves, whether reports, report-derived labels\cite{irvin2019chexpert,johnson2019mimiccxr} or radiologists' annotations\cite{nguyen2022vindr,ma2025ark}. When a finding the reader missed is labelled absent in training and test data alike, a model that also misses it is scored as correct. Revealing these blind spots therefore requires an independent reference such as pathology, CT, follow-up imaging or subsequent clinical events.

Same-patient chest CT could supply this reference as a teacher during training. Labels referenced to CT have already improved nodule detection by deep learning\cite{kim2024nodule}. CT reports name findings confirmed in cross-section, and 3D CT volumes record the density of every tissue. CT shows coronary artery calcium, which predicts coronary events beyond standard risk factors\cite{detrano2008mesa} and refines guideline risk estimates for atherosclerotic cardiovascular disease (ASCVD) events\cite{arnett2019prevention}, although radiologists omitted coronary artery calcium from about a third of reports of CT scans that showed it\cite{balakrishnan2017cac}. CT also contains information on bone mineral density\cite{pickhardt2013opportunistic}, and lower bone mineral density predicts future osteoporotic fracture\cite{marshall1996bmd}. Whether a radiograph model learns more from these teachers, alone or combined, than from its own reports, even with far fewer training pairs, remains unknown.

\begin{figure*}[!t]
\centering
\includegraphics[width=\linewidth]{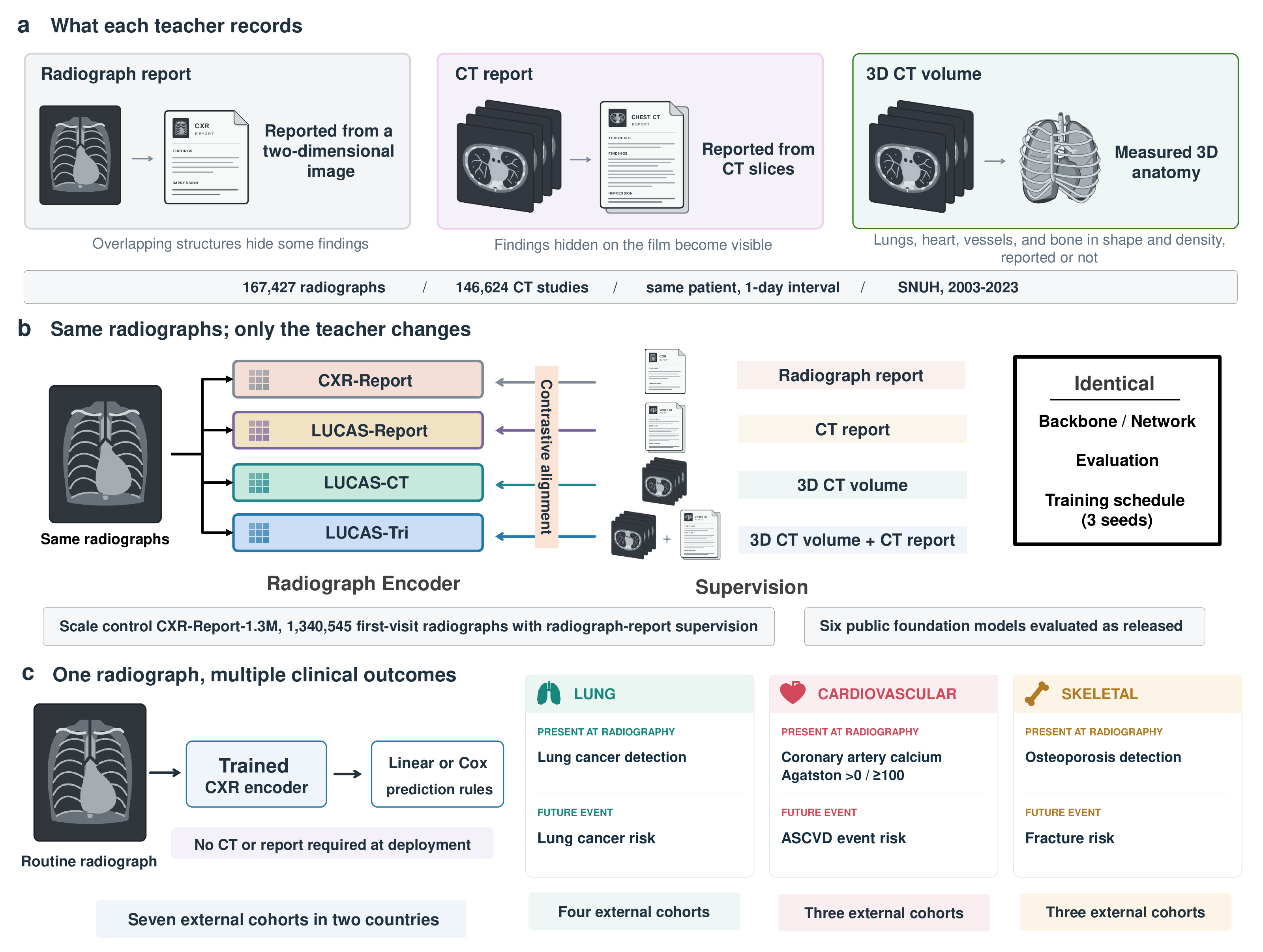}
\caption{\textbf{A chest CT teaches the radiograph model during training and is not needed at deployment.}
\textbf{a}, At two Seoul National University Hospital (SNUH) centres, a tertiary hospital and health-screening centre (2003-2023), $167,427$ radiographs were paired within 1 day with $146,624$ same-patient chest CTs (Extended Data Fig.~\ref{fig:ed_flow}).
\textbf{b}, Radiographs, network, training schedule and three seeds were held fixed, and only the teacher changed. CXR-Report-1.3M ($1,340,545$ first-visit radiographs) controls for data scale; six public foundation models were evaluated as released.
\textbf{c}, Prediction rules (linear or Cox models on frozen features of a single radiograph), fitted at SNUH, were applied unchanged in seven external cohorts (Extended Data Table~\ref{tab:ed_cohorts}). CXR, chest X-ray; ASCVD, atherosclerotic cardiovascular disease.}
\label{fig:design}
\end{figure*}

Here we show that chest CT as a teacher expands what a model learns from a single radiograph, judged against reference standards that do not depend on reading the radiograph. To our knowledge, LUCAS (Learning Using Chest CT As Supervision) is the first chest-radiograph foundation model trained at scale on real clinical radiographs paired with same-patient CT volumes and CT reports. Earlier approaches used radiographs simulated from CT\cite{you2025x2ctclip,yang2026xwin}, CT scout images\cite{sun2026deer} or task-specific real pairs\cite{cahan2025xray2ctpa}. Holding the 167,427 CT-paired radiographs, network and training schedule fixed, we changed only the teacher, training radiograph models supervised by the conventional radiograph report (CXR-Report; CXR, chest X-ray), the CT report (LUCAS-Report), the CT volume (LUCAS-CT) or both (LUCAS-Tri; Fig.~\ref{fig:design}). Every model read only the radiograph when tested. Two controls tested whether a larger training set could substitute for a better teacher. First, a radiograph-report-supervised model was trained on 1.34 million first-visit radiographs (CXR-Report-1.3M). Second, LUCAS-Tri was trained on nested subsets comprising 10\% and 30\% of the pairs.

Across seven external cohorts (Extended Data Table~\ref{tab:ed_cohorts}), LUCAS-Tri significantly outperformed CXR-Report on all 15 comparisons of lung, cardiovascular and skeletal outcomes. Even when trained on only 16,777 CT pairs, it ranked above CXR-Report-1.3M on all 15, significantly on 13. CT reports added most over radiograph reports for lung cancer risk and coronary calcium, and CT volumes over CT reports for osteoporosis and fracture risk. We release training and adaptation code and the pretrained LUCAS-Report, LUCAS-CT and LUCAS-Tri weights.

\section{Methods}\label{sec:methods}

\subsection{Ethics and study oversight}

This retrospective multicentre study used data from Seoul National University Hospital (SNUH) and three other hospitals in South Korea, referred to as Hospitals A, B and C (two tertiary and one municipal hospital). It was approved by the institutional review boards of all participating hospitals (IRB nos.\ 2407-073-1552, 2108-069-1244 and 2509-108-1676). Informed consent was waived owing to the retrospective use of de-identified medical records and imaging. The study was not registered, and patients and the public were not involved in its design, conduct or reporting. Analyses of the National Lung Screening Trial (NLST)\cite{nlst2011} and the Prostate, Lung, Colorectal and Ovarian (PLCO) Cancer Screening Trial\cite{oken2011plco} were conducted under approved National Cancer Institute Cancer Data Access System (CDAS) project agreements. MIMIC-CXR\cite{johnson2019mimiccxr}, MIMIC-IV\cite{johnson2023mimiciv} and VinDr-CXR\cite{nguyen2022vindr} were accessed under credentialed PhysioNet agreements. The Kosin University Gospel Hospital lung cancer cohort (Kosin), constructed under the Korean National Information Society Agency AI-Hub initiative, was evaluated offline by one author inside the designated data safe zone, and only aggregate metrics were exported.

\subsection{Development cohort and patient partition}

From 18 April 2003 to 31 December 2023, the SNUH archive covered two centres with no patient overlap, the main tertiary hospital and the SNUH Healthcare System Gangnam Center, a health-screening centre. Of its chest CTs, 303,844 examinations from 299,675 patients were linked to longitudinal clinical records (Fig.~\ref{fig:design}a, Extended Data Fig.~\ref{fig:ed_flow} and Extended Data Table~\ref{tab:ed_cohorts}). CT protocol was verified from aortic attenuation and acquisition metadata rather than uncurated DICOM headers (protocol counts in Supplementary Note~5).

Patients were partitioned once into training ($n = 243,148$ patients; $246,515$ CTs), validation ($n = 11,030$; $11,189$ CTs) and internal test ($n = 45,497$; $46,140$ CTs) splits by a deterministic patient-identifier hash, stratified by pairing availability, site, sex, era, CT protocol and clinical outcomes. Patients in bone-density and fracture cohorts outside the CT archive were partitioned by patient key (60\% training, 10\% validation, 30\% test). All $65,281$ unique validation and test patients across every task were excluded from every pretraining corpus, including those of the CT teacher, the text encoder and the scale control. Cross-checks of patient, radiograph and CT study identifiers confirmed zero overlap.

\subsection{Radiograph-CT pairing and scale control}

Frontal (posteroanterior (PA) or anteroposterior) chest radiographs from SNUH training patients were eligible for the paired pretraining set when a chest CT was acquired within one calendar day ($175,047$ candidate radiographs; counts for other intervals in Supplementary Note~5). After quality filtering (Supplementary Note~5), 167,427 training radiographs remained, paired with 146,624 chest CT studies ($94.3\%$ on the day of the radiograph; protocol counts in Supplementary Note~5), with $5,547$ validation radiographs paired with $4,839$ CTs. Each radiograph was padded to a square and resized to $560 \times 560$ pixels (pre-processing and pretraining augmentation in Supplementary Note~5).

The data-scale control (CXR-Report-1.3M) used all 1,340,545 first-visit frontal radiographs from 1,338,786 SNUH training patients (report composition and sampling in Supplementary Note~5). Nested 30\% ($50,273$ radiographs) and 10\% ($16,777$ radiographs) scaling subsets were drawn at the patient level from the 167,427 paired radiographs.

\subsection{Encoder, teachers and pretraining}

All radiograph models we trained shared one vision transformer\cite{dosovitskiy2021vit} (ViT-B/14; $86.6\text{M}$ parameters; architecture details in Supplementary Note~5). No MIMIC-CXR image entered any stage of our pretraining, so MIMIC remained external.

The 3D CT volume teacher, a chest-CT foundation encoder trained with JECT joint-embedding predictive learning\cite{ko2026ject} on SNUH training-split CTs and the public CT-RATE dataset\cite{hamamci2026ctrate} (volumes resampled to 1.5-mm isotropic voxels), represented each CT volume by 343 frozen 1,024-dimensional patch tokens. A CT-protocol-conditioned attention pooler mapped these tokens into a shared embedding space (Supplementary Note~5). The text encoder (chest2vec\cite{chest2vec_labeler}, Qwen3-Embedding 0.6B\cite{zhang2025qwen3embedding} adapted to SNUH training-split chest radiology text) processed the findings and impression of CT reports or radiograph reports (token limits in Supplementary Note~5). Its weights were frozen except for low-rank adaptation (LoRA)\cite{hu2022lora} adapters (Supplementary Note~5). Radiograph features (class token, \texttt{[CLS]}, concatenated with the mean patch token; $1,536$ dimensions) were projected linearly to the same space by heads used during pretraining only.

On the 167,427 paired radiographs, with patients, encoder, seeds and schedule held fixed, CXR-Report aligned radiographs with radiograph reports (as did CXR-Report-1.3M on its radiographs), LUCAS-Report with CT reports and LUCAS-CT with CT volumes. LUCAS-CT averaged two radiograph-to-CT-volume losses, one through the protocol-conditioned pooler and one unconditioned, and LUCAS-Tri added the radiograph-to-CT-report loss to this average with weight 1. Alignment minimised the bidirectional pairwise sigmoid contrastive loss (SigLIP\cite{zhai2023siglip}), treating radiographs sharing a CT examination or identical report text as mutual positives and masking same-patient pairs from negatives. Each run lasted 20 epochs, with hyperparameters identical across models (Supplementary Note~5). All five primary models (these four and CXR-Report-1.3M) and the scaling arms were trained with three seeds (42, 43 and 44; Supplementary Note~1). One checkpoint per run was selected on the SNUH validation split by cross-modal retrieval (metrics in Supplementary Note~5), never on downstream task labels or test data.

\subsection{Public comparator models}

We evaluated fixed released checkpoints of three label- or text-supervised models (Ark+\cite{ma2025ark}, MedSigLIP\cite{sellergren2026medsiglip} and CLEAR\cite{clearcomparator}) and three image self-supervised models (RAD-DINO\cite{perezgarcia2025raddino}, EVA-X\cite{yao2025evax} and CheXFound\cite{yang2025chexfound}), each with its native preprocessing (input sizes and representations in Supplementary Note~5; pretraining data in Supplementary Table~3). All six had prediction rules fitted on the same SNUH training patients and used the same bootstrap resamples and local-adaptation draws as our models, including at Kosin. All six were pretrained with MIMIC-CXR, and Ark+ also with VinDr-CXR, so their scores on those cohorts are not independent external tests.

\subsection{Evaluation and external cohorts}

Each clinical task used a prediction rule, a linear model on frozen radiograph features, fitted once on SNUH training-split patients (training and validation patients for coronary artery calcium) and applied unchanged to SNUH test patients and seven external clinical cohorts (Extended Data Table~\ref{tab:ed_cohorts}). Each rule output a continuous score without a clinical decision threshold. Pre-processing, quality checks and outcome ascertainment were the same for every patient irrespective of age, sex or race. Our encoders used the L2-normalised $1,536$-dimensional feature defined above, and every clinical test cohort used one radiograph per patient. Binary endpoints used L2-regularised logistic regression with inverse-prevalence class weighting, fitted on all positives and up to $10\times$ sampled negatives. Time-to-event endpoints used linear Cox proportional-hazards models. Hyperparameters were fixed, except for coronary artery calcium and atherosclerotic cardiovascular disease (ASCVD) events (selection in Supplementary Note~5). Endpoint definitions and local adaptation are described in Appendix~\ref{app:methods}.

\subsection{Statistical analysis}

No sample size was calculated; all eligible patients were used, and precision is shown by confidence intervals. Outcomes were not imputed. Patients with missing follow-up or none after the radiograph were excluded, and 259 NLST patients without recorded age or sex were excluded from the age-and-sex analyses. Because rules were applied without local recalibration, only discrimination is reported. AUROC and Harrell's $C$ differences are expressed in percentage points; tables and absolute-performance plots use the original 0-1 scale. Harrell's $C$-index over all follow-up was pre-specified for comparing models; time-specific measures such as Uno's $C$-index at a fixed horizon address clinical prediction and are reported in a separate analysis. For three-seed models, each estimate is the mean of the per-seed metrics, with the across-seed standard deviation (SD).

Across benchmark tables, 95\% CIs (bootstrap percentile intervals) and two-sided $P$ values came from the same 1,000 shared patient-level resamples (2,000 for coronary artery calcium) of the seed-averaged metric. Multiplicity across benchmark rows was controlled by Benjamini-Hochberg false discovery rate $q$ values from the pre-specified central evaluation (and across pairwise comparisons within the Kosin safe-zone run). Task-level estimates averaged the three-seed external AUROC or $C$-index over the centrally scored cohorts of each clinical task (lung cancer detection in MIMIC, because Kosin per-patient scores remained at the site; coronary artery calcium detection over Hospital A and Hospital C at $>0$ and $\geq 100$). The post hoc analyses are listed in Supplementary Note~1; none altered the confirmatory tests. Pre-specified subgroup analyses and demographic fairness gaps are reported descriptively with 95\% patient-bootstrap CIs (Supplementary Note~4; additional methods in Supplementary Note~5).

For risk prediction tasks, AUPRC was computed at a fixed horizon with inverse-probability-of-censoring weights from the Kaplan-Meier censoring distribution, refitted in every resample. The horizon was 6 years for lung cancer, matching the risk model used for screening eligibility\cite{tammemagi2014plcoall}, and 10 years for fracture at Hospital A and Hospital B, matching FRAX\cite{kanis2008frax}. For ASCVD events and fracture in MIMIC it was 5 years, because MIMIC follow-up did not exceed 9 years and could not support the 10-year horizon of cardiovascular risk equations\cite{goff2014pce}. Extended Data Fig.~\ref{fig:ed_auprc} pairs AUPRC with the time-dependent AUROC at the same horizon and weights.

\subsection{Confirmatory and sensitivity analyses}

Seven external confirmatory hypotheses, their pooling and their multiplicity adjustment were pre-specified in a timestamped analysis plan, available from the corresponding author on request (Supplementary Note~1). Each tested the difference $\text{LUCAS-Tri} - \text{CXR-Report}$ for lung cancer risk ($H_1$; NLST, PLCO set 2 and MIMIC), fracture risk ($H_2$; major osteoporotic fracture; Hospital A, Hospital B and MIMIC), coronary artery calcium detection at Agatston score $>0$, $\geq 100$, $>400$ and their mean ($H_{3\text{a-d}}$; Hospital A) and osteoporosis detection ($H_4$; Hospital A and Hospital B). Primary inference used patient-sampling standard errors from the shared paired bootstrap resamples defined above and normal-approximation 95\% CIs. Within each hypothesis, the cohorts named in the plan were pooled by common-effect inverse-variance weighting, with Holm step-down adjustment over the seven tests at two-sided $\alpha = 0.05$. A pre-specified sensitivity analysis added each model's across-seed variance of the metric, divided by three, to the patient-sampling variance; the same interval was applied to each centrally scored external comparison. A second sensitivity analysis re-estimated the multi-cohort pools by restricted maximum-likelihood (REML) random-effects meta-analysis with Hartung-Knapp intervals (Extended Data Table~\ref{tab:ed_confirmatory}). ASCVD events were pre-specified as secondary.

Sensitivity analyses used the stored per-patient scores without refitting any image prediction rule (Extended Data Tables~\ref{tab:ed_sensitivity} and \ref{tab:ed_sensitivity2}). A landmark analysis removed patients with an event or censoring within 1 year of the radiograph (also 2 years for lung cancer and 90 days for fracture). For risk prediction tasks, each model's standardised score was combined with age, age squared and sex in Cox models fitted by 5-fold cross-fitting within each external cohort. Osteoporosis detection and fracture risk were repeated in patients aged 50 years or older.

\section{Results}\label{sec:results}

\subsection{External benchmark across organ systems}
\begin{figure*}[!t]
\centering
\includegraphics[width=\linewidth]{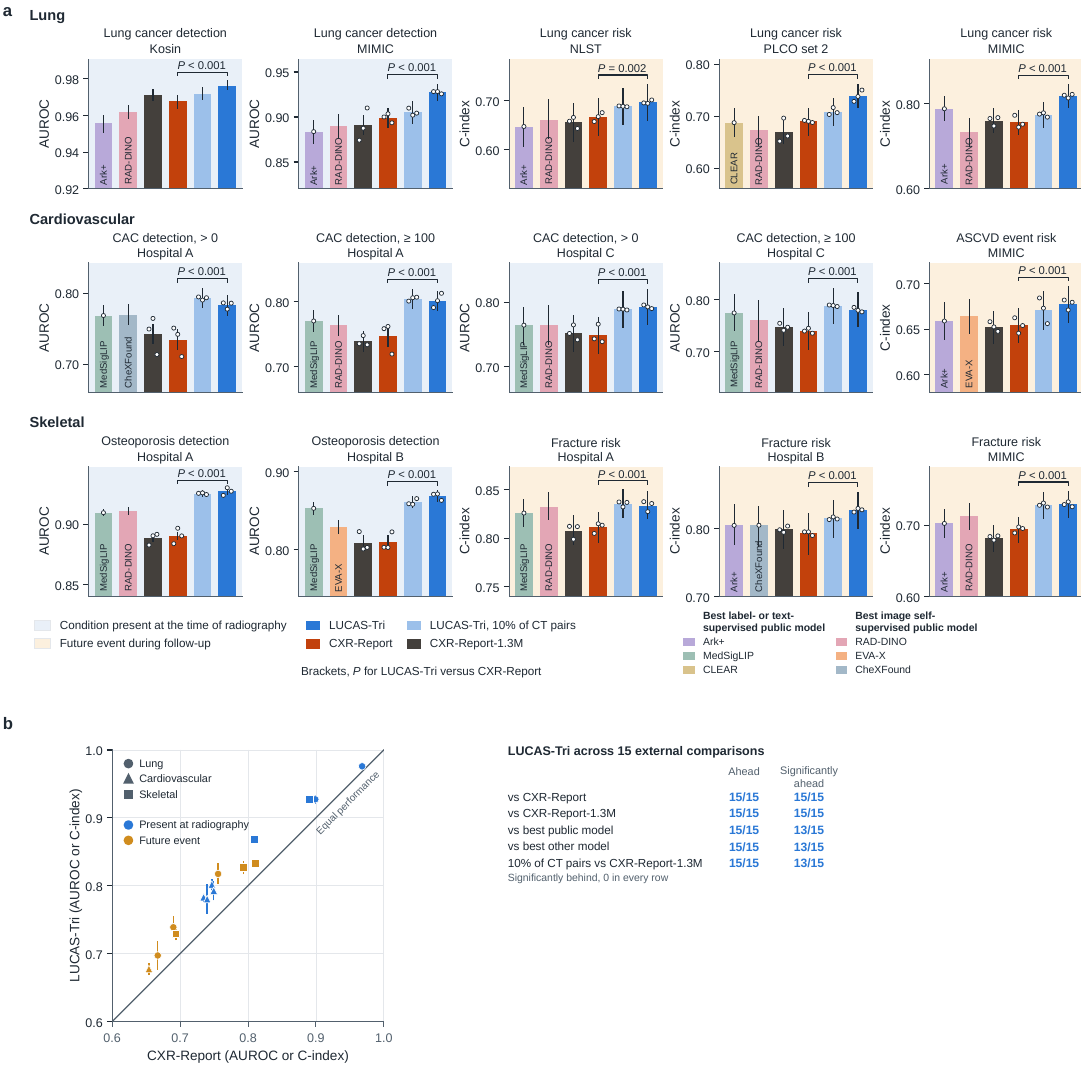}
\caption{\textbf{CT supervision improves external prediction across lung, cardiovascular and skeletal outcomes.}
\textbf{a}, External AUROC or $C$-index on $15$ comparisons with SNUH prediction rules applied unchanged; Hospital B fracture excludes the first year. Public-model bars, best label- or text-supervised and image self-supervised models per comparison (single run); other bars, three-seed means; circles, seeds (none for site-run Kosin); error bars, 95\% patient-bootstrap CIs (site-reported for Kosin). Brackets, two-sided paired bootstrap $P$ for LUCAS-Tri versus CXR-Report.
\textbf{b}, LUCAS-Tri against CXR-Report; vertical lines, paired 95\% CIs of the difference. Right, comparisons on which LUCAS-Tri was ahead and significantly ahead of each comparator (CI excluding zero; best other model, strongest of the public models, CXR-Report and CXR-Report-1.3M per comparison); bottom row, LUCAS-Tri trained on 10\% of CT pairs against CXR-Report-1.3M. Patient numbers and differences, Extended Data Tables~\ref{tab:ed_confirmatory} and \ref{tab:ed_external} and Supplementary Tables~1 and 2. CAC, coronary artery calcium at the stated Agatston score threshold.}
\label{fig:benchmark}
\end{figure*}

LUCAS transfers information from CT to a radiograph encoder through contrastive alignment (Fig.~\ref{fig:design}b and Methods). A frozen 3D encoder represents each CT volume as 343 tokens, which a CT-protocol-conditioned attention pooler maps into an embedding space shared with the radiograph, and a text encoder maps CT reports into the same space. After training, the CT and text branches are discarded, and linear or Cox prediction rules read the frozen radiograph features.

LUCAS-Tri outperformed CXR-Report in all seven pre-specified confirmatory tests, covering lung cancer risk, fracture risk, osteoporosis detection and coronary artery calcium detection at three Agatston score thresholds ($>0$, $\geq 100$ and $>400$) and their mean (each Holm $P < 0.001$; Extended Data Table~\ref{tab:ed_confirmatory}). It also significantly outperformed CXR-Report on all 15 external clinical comparisons, each one endpoint in one cohort (paired 95\% confidence intervals (CIs) excluding zero; Fig.~\ref{fig:benchmark} and Extended Data Table~\ref{tab:ed_external}). Because these comparisons share patients within cohorts, this count describes consistency. The four matched models were trained on the same 167,427 CT-paired radiographs from Seoul National University Hospital (SNUH), with metrics averaged over three training seeds (Fig.~\ref{fig:design}a,b and Extended Data Fig.~\ref{fig:ed_flow}). Prediction rules, task-specific linear or Cox models on frozen radiograph features, were fitted once at SNUH and applied unchanged in seven external cohorts. Three cohorts came from the United States, namely the National Lung Screening Trial (NLST), set 2 of the Prostate, Lung, Colorectal and Ovarian Cancer Screening Trial (PLCO), and MIMIC (MIMIC-CXR radiographs linked to MIMIC-IV hospital records). The other four came from South Korea, namely Hospitals A, B and C and a public lung cancer dataset of Kosin University Gospel Hospital (Kosin; Fig.~\ref{fig:design}c, Extended Data Table~\ref{tab:ed_cohorts} and Supplementary Table~5).

On the area under the precision-recall curve (AUPRC), LUCAS-Tri ranked above CXR-Report on all 15 comparisons, significantly on 14 (Extended Data Fig.~\ref{fig:ed_auprc} and Supplementary Data~1). In held-out SNUH test patients, LUCAS-Tri ranked above CXR-Report on all 7 internal comparisons, significantly on 5 ($+1.0$ to $+4.8$ percentage points; one point is 0.01), with 95\% CIs including zero only for lung cancer risk ($-0.1$ to $+2.8$) and fracture risk ($-0.2$ to $+3.3$; Supplementary Table~6).

For lung cancer detection, the area under the receiver operating characteristic curve (AUROC) rose from CXR-Report to LUCAS-Tri by $+2.8$ points in MIMIC (95\% CI $+2.2$ to $+3.5$) and by $+0.9$ points in the Kosin case-control set ($+0.7$ to $+1.1$; Extended Data Table~\ref{tab:ed_external}). Across 45,591 participants in NLST, PLCO set 2 and MIMIC (943 cancers), the pooled concordance index ($C$-index) for lung cancer risk rose from 0.708 with CXR-Report to 0.759 with LUCAS-Tri; the inverse-variance pooled difference was $+5.0$ points (95\% CI $+4.0$ to $+6.0$; Extended Data Table~\ref{tab:ed_confirmatory}).

The gains extended to all five cardiovascular and all five skeletal comparisons (Fig.~\ref{fig:benchmark} and Extended Data Tables~\ref{tab:ed_confirmatory} and \ref{tab:ed_external}). For coronary artery calcium detection, AUROC at Agatston score $>0$ rose by $+4.9$ points at Hospital A (95\% CI $+4.2$ to $+5.5$) and $+4.3$ points at Hospital C ($+2.9$ to $+5.8$), and at $\geq 100$ by $+5.5$ ($+4.7$ to $+6.4$) and $+4.1$ points ($+1.9$ to $+6.2$). The $C$-index for ASCVD event risk in MIMIC rose by $+2.4$ points ($+1.4$ to $+3.3$). AUROC for osteoporosis detection against dual-energy X-ray absorptiometry (DXA) improved by a pooled $+4.0$ points across Hospitals A and B (95\% CI $+3.8$ to $+4.1$), and the $C$-index for fracture risk (major osteoporotic fracture) improved by $+2.3$ points across Hospitals A and B and MIMIC ($+1.8$ to $+2.7$; Methods).

The gains in the three risk prediction tasks persisted in two sensitivity analyses. After exclusion of patients with an event or censoring within a year of the radiograph, LUCAS-Tri remained significantly above CXR-Report on all 7 risk prediction comparisons ($+2.5$ to $+6.2$ points; lung cancer risk $+3.3$ ($+0.8$ to $+5.7$), $+5.5$ ($+3.6$ to $+7.3$) and $+6.2$ points ($+4.1$ to $+8.4$) in NLST, PLCO set 2 and MIMIC). When age and sex were added to both models, LUCAS-Tri remained significantly above CXR-Report on all 7 ($+1.5$ to $+5.0$ points; Extended Data Table~\ref{tab:ed_sensitivity}). With Uno's $C$-index at each horizon in place of Harrell's $C$, it also remained significantly above CXR-Report on all 7 ($+2.0$ to $+6.4$ points; $+2.6$ to $+7.2$ after excluding the first year).

\subsection{Supervision quality versus data scale}

A larger report-supervised training set did not close the gap to CT supervision. CXR-Report-1.3M, trained like CXR-Report but on 1,340,545 first-visit SNUH radiographs, improved on CXR-Report for radiologist-labelled findings on VinDr-CXR\cite{nguyen2022vindr} ($+1.3$ points, 95\% CI $+0.6$ to $+2.1$; Supplementary Table~1). Yet LUCAS-Tri significantly outperformed CXR-Report-1.3M on all 15 external clinical comparisons (Fig.~\ref{fig:benchmark} and Supplementary Table~2). Trained on only 16,777 CT pairs, a tenth of the paired set and one eightieth as many radiographs, LUCAS-Tri ranked above CXR-Report-1.3M on all 15, significantly on 13 (Fig.~\ref{fig:benchmark}b and Supplementary Table~1).

The 1.34 million first-visit radiographs differ from the paired set in case mix as well as in number, because the paired set required a same-patient CT within 1 day. Within the paired set, which holds case mix fixed, LUCAS-Tri trained on 10\% of the pairs ranked above CXR-Report trained on the full set on all 15, significantly on 14 (Supplementary Table~1).

LUCAS-Tri ranked above the strongest of CXR-Report, CXR-Report-1.3M and six public foundation models (Methods) on each of the 15 comparisons, significantly on 13 (unadjusted paired 95\% CIs; Fig.~\ref{fig:benchmark}a,b; Supplementary Table~2 and Supplementary Data~1). Each public model was pretrained on 231,483 to 987,733 radiographs (Supplementary Table~3). The strongest public model varied across comparisons, and each of the six led at least once (Fig.~\ref{fig:benchmark}a and Supplementary Table~2).

\subsection{CT report versus CT volume}
\begin{figure*}[!t]
\centering
\includegraphics[width=\linewidth]{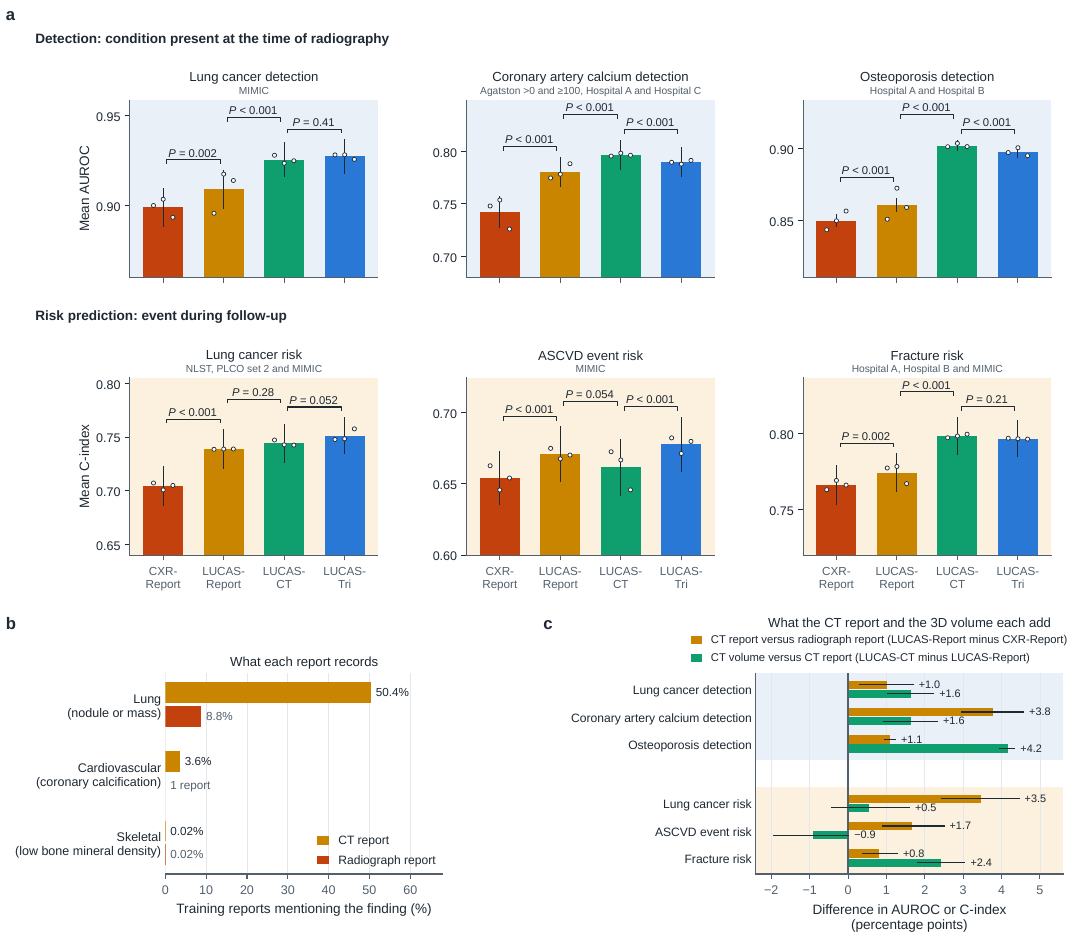}
\caption{\textbf{CT reports improve on radiograph reports where they record the finding more often, and CT volumes improve on CT reports for the skeletal tasks.}
\textbf{a}, External AUROC for detection tasks (top) and $C$-index for risk prediction tasks (bottom), averaged over the centrally scored cohorts and Agatston score thresholds named in each panel (fracture risk, major osteoporotic fracture). Bars, three-seed means; circles, seeds; error bars, 95\% patient-bootstrap CIs; brackets, two-sided bootstrap $P$ for adjacent models.
\textbf{b}, Share of the $167,427$ paired radiograph and CT training reports affirmatively mentioning each finding.
\textbf{c}, Difference in AUROC or $C$-index (percentage points), LUCAS-Report minus CXR-Report and LUCAS-CT minus LUCAS-Report, for each task in \textbf{a}; lines, 95\% bootstrap CIs (Supplementary Note~1). Shading in \textbf{a} and \textbf{c}, blue detection, beige risk prediction.}
\label{fig:decomp}
\end{figure*}

LUCAS-Report, supervised by CT reports, significantly outperformed CXR-Report in all six clinical tasks, and LUCAS-CT, supervised by 3D CT volumes, significantly outperformed LUCAS-Report in four (Fig.~\ref{fig:decomp}a and Supplementary Note~1). Of the six, three were detection tasks, which identify a condition present at the time of radiography, namely lung cancer detection, coronary artery calcium detection (calcium scored on CT) and osteoporosis detection (defined by DXA). The other three were risk prediction tasks, which rank patients by a future event, namely lung cancer risk, ASCVD event risk and fracture risk (major osteoporotic fracture). Metrics for each task were averaged over its external cohorts other than Kosin, which was scored at its own site.

Switching from radiograph reports to CT reports gave the largest gains for lung cancer risk ($+3.5$ points, 95\% CI $+2.4$ to $+4.5$) and coronary artery calcium detection ($+3.8$ points, $+3.0$ to $+4.6$). Gains on the other four tasks were smaller but significant ($+0.8$ to $+1.7$ points; Fig.~\ref{fig:decomp}c). Across the training pairs, CT reports mentioned the findings underlying lung cancer risk and coronary artery calcium detection more often than radiograph reports did (Fig.~\ref{fig:decomp}b). Lung nodules or masses were affirmatively mentioned in 8.8\% of radiograph reports and 50.4\% of CT reports, and coronary calcification was mentioned in 3.6\% of CT reports but in 1 of 167,427 radiograph reports (Supplementary Note~2).

LUCAS-CT showed its largest gains over LUCAS-Report on the skeletal tasks, where CT reports rarely mention bone mineral density. Low bone mineral density was mentioned in the CT reports of 41 of 167,427 training pairs (0.02\%), and in neither report for any of 637 SNUH training patients meeting the DXA threshold (Supplementary Note~2). The gain of LUCAS-CT over LUCAS-Report was largest for osteoporosis detection ($+4.2$ points, 95\% CI $+4.0$ to $+4.3$) and fracture risk ($+2.4$ points, $+1.8$ to $+3.0$). Gains were smaller but significant for lung cancer detection ($+1.6$ points, $+1.0$ to $+2.2$) and coronary artery calcium detection ($+1.6$ points, $+0.9$ to $+2.3$), and differences were not significant for lung cancer risk ($+0.5$ points, $-0.4$ to $+1.6$) or ASCVD event risk ($-0.9$ points, $-1.9$ to $+0.0$; Fig.~\ref{fig:decomp}c).

Adding the CT report to the volume (LUCAS-Tri versus LUCAS-CT) raised performance on ASCVD event risk ($+1.6$ points, 95\% CI $+0.8$ to $+2.4$), the one task on which LUCAS-CT had scored numerically below LUCAS-Report. By contrast, it changed the other five tasks by less than 1 point ($-0.7$ to $+0.7$; Fig.~\ref{fig:decomp}a). Across the 15 external comparisons, LUCAS-CT was significantly above LUCAS-Tri on 5 and below it on 2, and LUCAS-Tri was significantly above LUCAS-Report on 10 and below it on none (Supplementary Table~2).

In a secondary analysis of 68 findings labelled from CT reports, the gain of LUCAS-Tri over CXR-Report was smallest on findings that radiograph reports name explicitly. Each finding was assigned to a tier by how radiograph reports record it, namely explicitly reported (6 findings), under-reported (37) or radiographically occult (25; Methods). These report-derived labels provide a secondary benchmark, not an independently adjudicated reference standard. Averaged over findings, LUCAS-Tri exceeded CXR-Report at SNUH by $+0.3$ points (95\% CI $+0.1$ to $+0.5$) on explicitly reported findings, $+1.8$ points ($+1.5$ to $+2.1$) on under-reported findings and $+2.1$ points ($+1.7$ to $+2.6$) on radiographically occult findings. In MIMIC, the gains were $+1.0$ ($+0.4$ to $+1.6$), $+2.1$ ($+1.6$ to $+2.6$) and $+2.8$ points ($+2.0$ to $+3.6$), respectively (Extended Data Fig.~\ref{fig:ed_visibility}a,c,d). By contrast, on VinDr-CXR, the only benchmark in this study whose reference is radiologists' reading of the radiograph\cite{nguyen2022vindr}, LUCAS-Tri scored 0.7 points below CXR-Report (95\% CI $-1.3$ to $-0.1$; Extended Data Fig.~\ref{fig:ed_visibility}a).

\subsection{Subgroups and local adaptation}
\begin{figure*}[!t]
\centering
\includegraphics[width=\linewidth]{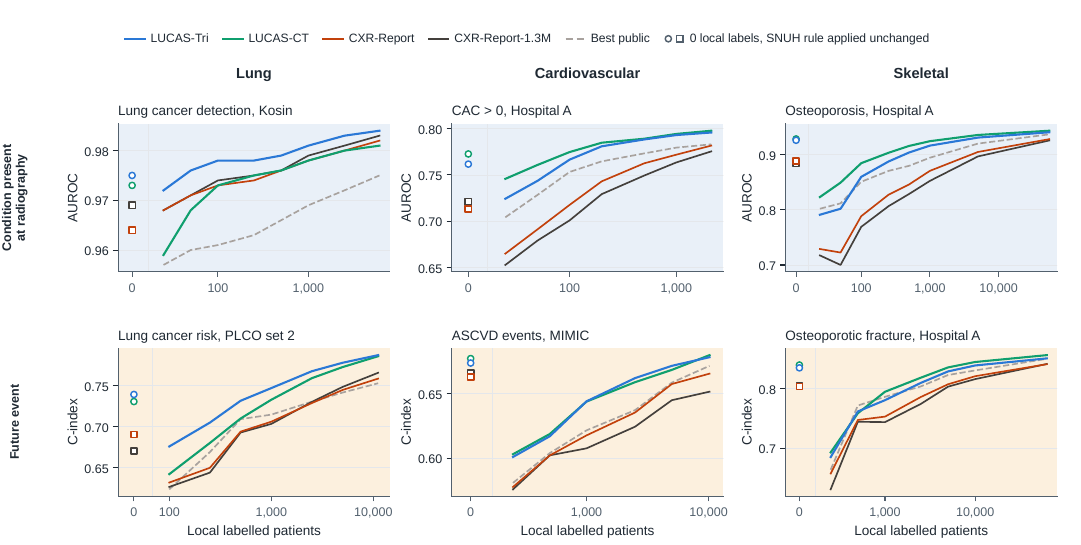}
\caption{\textbf{Local adaptation at external sites.}
AUROC or $C$-index on held-out local test sets after refitting prediction rules on prevalence-matched local samples, from $25$ patients to the full local pool. Each panel shows the cohort with the largest number of positives or events in its local pool (all cohorts, Extended Data Fig.~\ref{fig:ed_adapt_all}; test sizes, Supplementary Data~3). Lines, means over repeated draws and three seeds; dashed, best of six public models. CAC, coronary artery calcium.}
\label{fig:clinical}
\end{figure*}

Across 76 pre-specified external subgroups of age, sex, race and smoking with at least 50 events, LUCAS-Tri ranked above CXR-Report in 75, significantly in 67, and was significantly below it in none (Extended Data Fig.~\ref{fig:ed_subgroups} and Supplementary Data~2). Subgroups overlap within cohorts, so these counts describe consistency. In the United States cohorts, LUCAS-Tri was significantly ahead in 9 of the 10 White and Black subgroups, the exception being ASCVD event risk in Black patients in MIMIC ($+1.8$ points, 95\% CI $-0.1$ to $+3.7$).

A hospital that adopts a model may have few patients with known outcomes, so we refitted only the prediction rules on prevalence-matched samples of each external cohort's own patients, from the smallest sample size for each task (25 to 1,000 patients) to the full local pool (Methods). The advantage of LUCAS-Tri over CXR-Report was larger with small samples than with the full pool for coronary artery calcium detection, osteoporosis detection and, in PLCO set 2 and MIMIC, lung cancer risk (Fig.~\ref{fig:clinical}, Extended Data Fig.~\ref{fig:ed_adapt_all} and Supplementary Data~3). For lung cancer risk in PLCO set 2, LUCAS-Tri exceeded CXR-Report by $+5.5$ points with 250 participants (all three seeds significantly ahead), against $+2.9$ points with the full local pool (all three). For osteoporosis detection at Hospital B, the gain was $+8.5$ points with 25 patients, against $+3.0$ points with the full pool (all three seeds significantly ahead at both). Among the lung cancer risk cohorts, NLST was the exception, with a larger advantage in the full pool ($+2.2$ points with 100 participants, no seed significantly ahead; $+4.5$ with the full pool, one seed). Across the 14 centrally scored adaptation curves (86 local sample sizes in six cohorts), the three-seed mean favoured LUCAS-Tri over CXR-Report at every sample size, with all three seeds significantly ahead at 44 and none significantly behind. Against the best of the six public models at each sample size, LUCAS-Tri was ahead at 79 of the 86 sample sizes and at most 1.1 points behind at the other 7 (Supplementary Data~3).

\section{Discussion}\label{sec:discussion}

Supervision by CT volumes and CT reports, used only in training, improved prediction of lung, cardiovascular and skeletal outcomes from the radiograph alone compared with supervision by radiograph reports, significantly on all 15 comparisons in seven external cohorts. Trained on a tenth of the pairs, LUCAS-Tri still ranked above CXR-Report-1.3M, trained on 1.34 million radiographs, on all 15 comparisons. Each comparison was scored against a reference standard not derived from reading the radiograph, namely lung cancer confirmed by pathology, trial adjudication or health records, CT calcium scores, DXA bone densitometry, or incident lung cancer, ASCVD events and fractures during follow-up.

The gains followed what each teacher records. CT reports mentioned lung nodules or masses in 50.4\% of training pairs, against 8.8\% for radiograph reports, and they gave the largest gains for lung cancer risk and coronary artery calcium detection. CT volumes contain information on bone mineral density, which CT reports rarely mention, and they gave the largest gains over CT reports for osteoporosis detection and fracture risk. By contrast, on VinDr-CXR, with reader labels\cite{nguyen2022vindr}, LUCAS-Tri scored 0.7 points below CXR-Report (95\% CI $-1.3$ to $-0.1$). CXR-Report, trained to reproduce readers, may agree with them more closely, or LUCAS-Tri may detect findings that readers missed and that are therefore labelled absent. This small difference on one dataset cannot distinguish these two explanations.

Because radiographs are taken in routine clinical practice, a CT-supervised radiograph model could flag patients for lung cancer screening, cardiovascular risk assessment or bone mineral density testing without an additional examination or its cost\cite{lu2020cxrlc,kamel2021cac,jang2022osteo,kim2026opportunistic}. In external cohorts from two countries, LUCAS-Tri ranked above CXR-Report in 75 of 76 subgroups defined by age, sex, race and smoking status, with a statistically significant difference in 67. This consistency matters because care pathways select or treat some groups less often, such as Black smokers for lung cancer screening\cite{aldrich2019uspstf} and men after hip fracture for osteoporosis treatment\cite{kiebzak2002men}. LUCAS is intended for adults with a routine frontal chest radiograph, with its outputs reviewed by clinicians to identify patients for whom CT or another confirmatory test should be considered. It is not intended for diagnosis or treatment decisions and does not replace CT.

This study was retrospective, drew pretraining data from one institution and assessed discrimination only, so absolute risks need local calibration before clinical use. CT-paired patients differed in case mix from other radiograph patients, although the 10\% paired-subset comparison holds case mix fixed. In the random-effects sensitivity analysis, the pooled gains for osteoporosis detection ($+4.8$ points, 95\% CI $-9.1$ to $+18.7$) and fracture risk ($+2.3$ points, $-0.6$ to $+5.2$) were not statistically significant because the gain differed between cohorts (Extended Data Table~\ref{tab:ed_confirmatory}). Hospitals A, B and C and Kosin are institutions separate from SNUH, but because patient identifiers are hospital-specific, the possibility that some of their patients were also among the SNUH training patients cannot be completely excluded. The CT teacher was frozen and read volumes resampled to 1.5-mm isotropic voxels, which are coarser than the native in-plane resolution of chest CT. Alignment used a standard pairwise sigmoid contrastive loss with fixed loss weights, so a higher-resolution or jointly trained teacher, or a different alignment objective, might transfer more. Whether acting on predictions improves clinical outcomes requires prospective evaluation.

Here, one reference examination supervised prediction across three organ systems. Earlier work paired electrocardiograms with echocardiography\cite{attia2019ecg,poterucha2025echonext}, retinal photographs with optical coherence tomography\cite{medeiros2019oct} and chest radiographs with spirometry\cite{ueda2024spirometry}, each for one clinical domain. In those pairs, the reference examination records a different physical signal, forms its image by a different principle or measures function, whereas a chest radiograph and CT both measure X-ray attenuation of the same anatomy. Because both examinations image the same anatomy, CT supervision can lead a radiograph model to learn a wider range of patterns in the radiograph, including subtle signs associated with findings seen on CT, and these patterns can support prediction. More generally, a more detailed examination of the same patient could serve as the teacher for a low-cost first-line test wherever the two are archived together. Each such pairing would then need evaluation in external cohorts against outcomes established without reading the first-line test.

\begingroup\small
\section*{Data availability}

NLST and PLCO are available via the NCI Cancer Data Access System (\url{https://cdas.cancer.gov}). MIMIC-CXR, MIMIC-IV and VinDr-CXR are available via PhysioNet (\url{https://physionet.org}) under credentialed data use agreements. The Kosin lung cancer dataset is available via the Korean AI-Hub safe-zone platform (\url{https://aihub.or.kr}). Clinical imaging and electronic health records from SNUH and the participating hospitals contain protected patient information and are not publicly available under Korean bioethics and privacy law and the conditions of institutional review board approval. Researchers can send a model as a software container to the corresponding author, and the authors will evaluate it on SNUH data and return the aggregate results. Source data underlying Figs.~2-4 and Extended Data Figs.~1-5 and Supplementary Data~1-3 are provided as ancillary files with this preprint.

\section*{Code availability}

Code is available at \url{https://github.com/lukeingawesome/LUCAS} under the MIT licence. It covers radiograph preprocessing, pretraining of LUCAS-Report, LUCAS-CT and LUCAS-Tri with the settings used here, feature extraction, few-label adaptation and evaluation metrics with patient-level bootstrap confidence intervals. It also includes a tutorial notebook and a demo that runs the three encoders on 20 public NIH ChestX-ray14 radiographs\cite{wang2017chestxray8} and checks the output against the expected features. The pretrained LUCAS-Report, LUCAS-CT and LUCAS-Tri encoders are available for non-commercial research use under a Creative Commons Attribution-NonCommercial 4.0 International (CC BY-NC 4.0) licence at \url{https://huggingface.co/lukeingawesome/LUCAS-Report}, \url{https://huggingface.co/lukeingawesome/LUCAS-CT} and \url{https://huggingface.co/lukeingawesome/LUCAS-Tri}. The CT-report text encoder used during training is available at \url{https://huggingface.co/lukeingawesome/chest2vec_0.6B_kor}. The CT volume teacher was trained with the JECT method\cite{ko2026ject} on institutional CT scans and the public CT-RATE dataset; the released code takes precomputed CT features from any CT encoder. The weights are provided for research and are not approved for clinical use.

\section*{Acknowledgements}
We thank the investigators and participants of the NLST and PLCO trials (NCI CDAS), the PhysioNet MIMIC-CXR/MIMIC-IV and VinDr-CXR teams, and the Kosin University Gospel Hospital data custodians for safe-zone access for the offline external evaluation. This research used datasets from The Open AI Dataset Project (AI-Hub, South Korea); all data information can be accessed through AI-Hub (\url{https://www.aihub.or.kr}).

\section*{Competing interests}
The authors declare no competing interests.

\section*{Correspondence}
\textbf{Correspondence and requests for materials} should be addressed to Chang Min Park (\texttt{morphius@snu.ac.kr}).\par

\endgroup

{\nodashbib\bibliographystyle{sn-nature}\bibliography{references}}

\begin{thebibliography}{10}
\expandafter\ifx\csname url\endcsname\relax
  \def\url#1{\burl{#1}}\fi
\expandafter\ifx\csname urlprefix\endcsname\relax\def\urlprefix{URL }\fi
\providecommand{\bibinfo}[2]{#2}
\providecommand{\eprint}[2][]{\url{#2}}
\providecommand{\doi}[1]{\url{https://doi.org/#1}}
\bibcommenthead

\bibitem{zhang2022convirt}
\bibinfo{author}{Zhang, Y.}, \bibinfo{author}{Jiang, H.},
  \bibinfo{author}{Miura, Y.}, \bibinfo{author}{Manning, C.~D.} \&
  \bibinfo{author}{Langlotz, C.~P.}
\newblock \bibinfo{title}{Contrastive learning of medical visual
  representations from paired images and text}.
\newblock \emph{\bibinfo{journal}{Proc. Mach. Learn. Res.}}
  \textbf{\bibinfo{volume}{182}}, \bibinfo{pages}{2--25}
  (\bibinfo{year}{2022}).

\bibitem{tiu2022chexzero}
\bibinfo{author}{Tiu, E.} \emph{et~al.}
\newblock \bibinfo{title}{Expert-level detection of pathologies from
  unannotated chest {X}-ray images via self-supervised learning}.
\newblock \emph{\bibinfo{journal}{Nat. Biomed. Eng.}}
  \textbf{\bibinfo{volume}{6}}, \bibinfo{pages}{1399--1406}
  (\bibinfo{year}{2022}).

\bibitem{ma2025ark}
\bibinfo{author}{Ma, D.}, \bibinfo{author}{Pang, J.}, \bibinfo{author}{Gotway,
  M.~B.} \& \bibinfo{author}{Liang, J.}
\newblock \bibinfo{title}{A fully open {AI} foundation model applied to chest
  radiography}.
\newblock \emph{\bibinfo{journal}{Nature}} \textbf{\bibinfo{volume}{643}},
  \bibinfo{pages}{488--498} (\bibinfo{year}{2025}).

\bibitem{lin2026transparent}
\bibinfo{author}{Lin, C.} \emph{et~al.}
\newblock \bibinfo{title}{Transparent chest radiograph foundation model enables
  explainable human disease profiling}.
\newblock \emph{\bibinfo{journal}{npj Digit. Med.}}
  \textbf{\bibinfo{volume}{9}}, \bibinfo{pages}{674} (\bibinfo{year}{2026}).

\bibitem{sellergren2026medsiglip}
\bibinfo{author}{Sellergren, A.} \emph{et~al.}
\newblock \bibinfo{title}{An open vision-language model for diverse medical
  applications}.
\newblock \emph{\bibinfo{journal}{Nat. Med.}} \textbf{\bibinfo{volume}{32}},
  \bibinfo{pages}{3695--3704} (\bibinfo{year}{2026}).

\bibitem{zhang2026radar}
\bibinfo{author}{Zhang, Q.} \emph{et~al.}
\newblock \bibinfo{title}{An expert-level generalist {AI} for abdominal {CT}
  diagnosis}.
\newblock \emph{\bibinfo{journal}{Science}} \textbf{\bibinfo{volume}{393}},
  \bibinfo{pages}{eaec6129} (\bibinfo{year}{2026}).

\bibitem{blankemeier2026merlin}
\bibinfo{author}{Blankemeier, L.} \emph{et~al.}
\newblock \bibinfo{title}{Merlin: a computed tomography vision-language
  foundation model and dataset}.
\newblock \emph{\bibinfo{journal}{Nature}} \textbf{\bibinfo{volume}{652}},
  \bibinfo{pages}{1318--1328} (\bibinfo{year}{2026}).

\bibitem{tarnoki2024lung}
\bibinfo{author}{T{\'a}rnoki, D.~L.} \emph{et~al.}
\newblock \bibinfo{title}{Lung imaging methods: indications, strengths and
  limitations}.
\newblock \emph{\bibinfo{journal}{Breathe}} \textbf{\bibinfo{volume}{20}},
  \bibinfo{pages}{230127} (\bibinfo{year}{2024}).

\bibitem{quekel1999miss}
\bibinfo{author}{Quekel, L. G. B.~A.}, \bibinfo{author}{Kessels, A. G.~H.},
  \bibinfo{author}{Goei, R.} \& \bibinfo{author}{van Engelshoven, J. M.~A.}
\newblock \bibinfo{title}{Miss rate of lung cancer on the chest radiograph in
  clinical practice}.
\newblock \emph{\bibinfo{journal}{Chest}} \textbf{\bibinfo{volume}{115}},
  \bibinfo{pages}{720--724} (\bibinfo{year}{1999}).

\bibitem{kim2004underreporting}
\bibinfo{author}{Kim, N.} \emph{et~al.}
\newblock \bibinfo{title}{Underreporting of vertebral fractures on routine
  chest radiography}.
\newblock \emph{\bibinfo{journal}{Am. J. Roentgenol.}}
  \textbf{\bibinfo{volume}{182}}, \bibinfo{pages}{297--300}
  (\bibinfo{year}{2004}).

\bibitem{irvin2019chexpert}
\bibinfo{author}{Irvin, J.} \emph{et~al.}
\newblock \bibinfo{title}{{CheXpert}: a large chest radiograph dataset with
  uncertainty labels and expert comparison}.
\newblock \emph{\bibinfo{journal}{Proc. AAAI Conf. Artif. Intell.}}
  \textbf{\bibinfo{volume}{33}}, \bibinfo{pages}{590--597}
  (\bibinfo{year}{2019}).

\bibitem{johnson2019mimiccxr}
\bibinfo{author}{Johnson, A. E.~W.} \emph{et~al.}
\newblock \bibinfo{title}{{MIMIC-CXR}, a de-identified publicly available
  database of chest radiographs with free-text reports}.
\newblock \emph{\bibinfo{journal}{Sci. Data}} \textbf{\bibinfo{volume}{6}},
  \bibinfo{pages}{317} (\bibinfo{year}{2019}).

\bibitem{nguyen2022vindr}
\bibinfo{author}{Nguyen, H.~Q.} \emph{et~al.}
\newblock \bibinfo{title}{{VinDr-CXR}: an open dataset of chest {X}-rays with
  radiologist's annotations}.
\newblock \emph{\bibinfo{journal}{Sci. Data}} \textbf{\bibinfo{volume}{9}},
  \bibinfo{pages}{429} (\bibinfo{year}{2022}).

\bibitem{kim2024nodule}
\bibinfo{author}{Kim, J.~Y.}, \bibinfo{author}{Ryu, W.-S.},
  \bibinfo{author}{Kim, D.} \& \bibinfo{author}{Kim, E.~Y.}
\newblock \bibinfo{title}{Better performance of deep learning pulmonary nodule
  detection using chest radiography with pixel level labels in reference to
  computed tomography: data quality matters}.
\newblock \emph{\bibinfo{journal}{Sci. Rep.}} \textbf{\bibinfo{volume}{14}},
  \bibinfo{pages}{15967} (\bibinfo{year}{2024}).

\bibitem{detrano2008mesa}
\bibinfo{author}{Detrano, R.} \emph{et~al.}
\newblock \bibinfo{title}{Coronary calcium as a predictor of coronary events in
  four racial or ethnic groups}.
\newblock \emph{\bibinfo{journal}{N. Engl. J. Med.}}
  \textbf{\bibinfo{volume}{358}}, \bibinfo{pages}{1336--1345}
  (\bibinfo{year}{2008}).

\bibitem{arnett2019prevention}
\bibinfo{author}{Arnett, D.~K.} \emph{et~al.}
\newblock \bibinfo{title}{2019 {ACC/AHA} guideline on the primary prevention of
  cardiovascular disease: a report of the {American College of
  Cardiology/American Heart Association} task force on clinical practice
  guidelines}.
\newblock \emph{\bibinfo{journal}{Circulation}} \textbf{\bibinfo{volume}{140}},
  \bibinfo{pages}{e596--e646} (\bibinfo{year}{2019}).

\bibitem{balakrishnan2017cac}
\bibinfo{author}{Balakrishnan, R.} \emph{et~al.}
\newblock \bibinfo{title}{Coronary artery calcification is common on nongated
  chest computed tomography imaging}.
\newblock \emph{\bibinfo{journal}{Clin. Cardiol.}}
  \textbf{\bibinfo{volume}{40}}, \bibinfo{pages}{498--502}
  (\bibinfo{year}{2017}).

\bibitem{pickhardt2013opportunistic}
\bibinfo{author}{Pickhardt, P.~J.} \emph{et~al.}
\newblock \bibinfo{title}{Opportunistic screening for osteoporosis using
  abdominal computed tomography scans obtained for other indications}.
\newblock \emph{\bibinfo{journal}{Ann. Intern. Med.}}
  \textbf{\bibinfo{volume}{158}}, \bibinfo{pages}{588--595}
  (\bibinfo{year}{2013}).

\bibitem{marshall1996bmd}
\bibinfo{author}{Marshall, D.}, \bibinfo{author}{Johnell, O.} \&
  \bibinfo{author}{Wedel, H.}
\newblock \bibinfo{title}{Meta-analysis of how well measures of bone mineral
  density predict occurrence of osteoporotic fractures}.
\newblock \emph{\bibinfo{journal}{BMJ}} \textbf{\bibinfo{volume}{312}},
  \bibinfo{pages}{1254--1259} (\bibinfo{year}{1996}).

\bibitem{you2025x2ctclip}
\bibinfo{author}{You, J.}, \bibinfo{author}{Gao, Y.}, \bibinfo{author}{Kim, S.}
  \& \bibinfo{author}{McIntosh, C.}
\newblock \bibinfo{title}{{X2CT-CLIP}: enable multi-abnormality detection in
  computed tomography from chest radiography via tri-modal contrastive
  learning}.
\newblock \bibinfo{howpublished}{Preprint at
  \url{https://arxiv.org/abs/2503.02162}} (\bibinfo{year}{2025}).

\bibitem{yang2026xwin}
\bibinfo{author}{Yang, Z.}, \bibinfo{author}{Wang, G.},
  \bibinfo{author}{Hendler, J.}, \bibinfo{author}{Kalra, M.~K.} \&
  \bibinfo{author}{Yan, P.}
\newblock \bibinfo{title}{{X-WIN}: building chest radiograph world model via
  predictive sensing}.
\newblock \emph{\bibinfo{journal}{Proc. IEEE/CVF Conf. Comput. Vis. Pattern
  Recognit.}} \bibinfo{pages}{6920--6930} (\bibinfo{year}{2026}).

\bibitem{sun2026deer}
\bibinfo{author}{Sun, Y.} \emph{et~al.}
\newblock \bibinfo{title}{{DEER}: a foundation model with dual-branch
  {CT}-enhanced embeddings for thoracoabdominal radiographs}.
\newblock \emph{\bibinfo{journal}{Lect. Notes Comput. Sci.}}
  \textbf{\bibinfo{volume}{16878}}, \bibinfo{pages}{108--118}
  (\bibinfo{year}{2027}).

\bibitem{cahan2025xray2ctpa}
\bibinfo{author}{Cahan, N.} \emph{et~al.}
\newblock \bibinfo{title}{{X-ray2CTPA}: leveraging diffusion models to enhance
  pulmonary embolism classification}.
\newblock \emph{\bibinfo{journal}{npj Digit. Med.}}
  \textbf{\bibinfo{volume}{8}}, \bibinfo{pages}{439} (\bibinfo{year}{2025}).

\bibitem{nlst2011}
\bibinfo{author}{{National Lung Screening Trial Research Team}}.
\newblock \bibinfo{title}{Reduced lung-cancer mortality with low-dose computed
  tomographic screening}.
\newblock \emph{\bibinfo{journal}{N. Engl. J. Med.}}
  \textbf{\bibinfo{volume}{365}}, \bibinfo{pages}{395--409}
  (\bibinfo{year}{2011}).

\bibitem{oken2011plco}
\bibinfo{author}{Oken, M.~M.} \emph{et~al.}
\newblock \bibinfo{title}{Screening by chest radiograph and lung cancer
  mortality: the {Prostate, Lung, Colorectal, and Ovarian (PLCO)} randomized
  trial}.
\newblock \emph{\bibinfo{journal}{JAMA}} \textbf{\bibinfo{volume}{306}},
  \bibinfo{pages}{1865--1873} (\bibinfo{year}{2011}).

\bibitem{johnson2023mimiciv}
\bibinfo{author}{Johnson, A. E.~W.} \emph{et~al.}
\newblock \bibinfo{title}{{MIMIC-IV}, a freely accessible electronic health
  record dataset}.
\newblock \emph{\bibinfo{journal}{Sci. Data}} \textbf{\bibinfo{volume}{10}},
  \bibinfo{pages}{1} (\bibinfo{year}{2023}).

\bibitem{dosovitskiy2021vit}
\bibinfo{author}{Dosovitskiy, A.} \emph{et~al.}
\newblock \bibinfo{title}{An image is worth 16x16 words: transformers for image
  recognition at scale}.
\newblock \emph{\bibinfo{journal}{Proc. Int. Conf. Learn. Represent.}}
  (\bibinfo{year}{2021}).

\bibitem{ko2026ject}
\bibinfo{author}{Ko, H.} \emph{et~al.}
\newblock \bibinfo{title}{{JECT}: addressing the context shortcut in
  joint-embedding predictive learning for chest {CT}}.
\newblock \bibinfo{howpublished}{Preprint at
  \url{https://arxiv.org/abs/2611.31849}} (\bibinfo{year}{2026}).

\bibitem{hamamci2026ctrate}
\bibinfo{author}{Hamamci, I.~E.} \emph{et~al.}
\newblock \bibinfo{title}{Generalist foundation models from a multimodal
  dataset for {3D} computed tomography}.
\newblock \emph{\bibinfo{journal}{Nat. Biomed. Eng.}}
  \textbf{\bibinfo{volume}{10}}, \bibinfo{pages}{1610--1628}
  (\bibinfo{year}{2026}).

\bibitem{chest2vec_labeler}
\bibinfo{author}{Ko, H.}, \bibinfo{author}{Yang, R.}, \bibinfo{author}{Lee, D.}
  \& \bibinfo{author}{Park, C.~M.}
\newblock \bibinfo{title}{{Chest2Vec}: a multipurpose text encoder conditioned
  by instructions for chest radiograph and computed tomography reports}.
\newblock \bibinfo{howpublished}{Preprint at
  \url{https://doi.org/10.21203/rs.3.rs-10799556/v1}} (\bibinfo{year}{2026}).

\bibitem{zhang2025qwen3embedding}
\bibinfo{author}{Zhang, Y.} \emph{et~al.}
\newblock \bibinfo{title}{{Qwen3 Embedding}: advancing text embedding and
  reranking through foundation models}.
\newblock \bibinfo{howpublished}{Preprint at
  \url{https://arxiv.org/abs/2506.05176}} (\bibinfo{year}{2025}).

\bibitem{hu2022lora}
\bibinfo{author}{Hu, E.~J.} \emph{et~al.}
\newblock \bibinfo{title}{{LoRA}: low-rank adaptation of large language
  models}.
\newblock \emph{\bibinfo{journal}{Proc. Int. Conf. Learn. Represent.}}
  (\bibinfo{year}{2022}).
\newblock \bibinfo{note}{\url{https://openreview.net/forum?id=nZeVKeeFYf9}}.

\bibitem{zhai2023siglip}
\bibinfo{author}{Zhai, X.}, \bibinfo{author}{Mustafa, B.},
  \bibinfo{author}{Kolesnikov, A.} \& \bibinfo{author}{Beyer, L.}
\newblock \bibinfo{title}{Sigmoid loss for language image pre-training}.
\newblock \emph{\bibinfo{journal}{Proc. IEEE/CVF Int. Conf. Comput. Vis.}}
  \bibinfo{pages}{11941--11952} (\bibinfo{year}{2023}).

\bibitem{clearcomparator}
\bibinfo{author}{Han, T.} \emph{et~al.}
\newblock \bibinfo{title}{{CLEAR}: an auditable foundation model for radiology
  grounded in clinical concepts}.
\newblock \emph{\bibinfo{journal}{Nat. Biomed. Eng.}}  (\bibinfo{year}{2026}).
\newblock \bibinfo{note}{\url{https://doi.org/10.1038/s41551-026-01741-4}}.

\bibitem{perezgarcia2025raddino}
\bibinfo{author}{P{\'e}rez-Garc{\'\i}a, F.} \emph{et~al.}
\newblock \bibinfo{title}{Exploring scalable medical image encoders beyond text
  supervision}.
\newblock \emph{\bibinfo{journal}{Nat. Mach. Intell.}}
  \textbf{\bibinfo{volume}{7}}, \bibinfo{pages}{119--130}
  (\bibinfo{year}{2025}).

\bibitem{yao2025evax}
\bibinfo{author}{Yao, J.} \emph{et~al.}
\newblock \bibinfo{title}{{EVA-X}: a foundation model for general chest {X}-ray
  analysis with self-supervised learning}.
\newblock \emph{\bibinfo{journal}{npj Digit. Med.}}
  \textbf{\bibinfo{volume}{8}}, \bibinfo{pages}{678} (\bibinfo{year}{2025}).

\bibitem{yang2025chexfound}
\bibinfo{author}{Yang, Z.} \emph{et~al.}
\newblock \bibinfo{title}{Chest {X}-ray foundation model with global and local
  representations integration}.
\newblock \emph{\bibinfo{journal}{IEEE Trans. Med. Imaging}}
  \textbf{\bibinfo{volume}{44}}, \bibinfo{pages}{4787--4799}
  (\bibinfo{year}{2025}).

\bibitem{tammemagi2014plcoall}
\bibinfo{author}{Tammem{\"a}gi, M.~C.} \emph{et~al.}
\newblock \bibinfo{title}{Evaluation of the lung cancer risks at which to
  screen ever- and never-smokers: screening rules applied to the {PLCO} and
  {NLST} cohorts}.
\newblock \emph{\bibinfo{journal}{PLoS Med.}} \textbf{\bibinfo{volume}{11}},
  \bibinfo{pages}{e1001764} (\bibinfo{year}{2014}).

\bibitem{kanis2008frax}
\bibinfo{author}{Kanis, J.~A.}, \bibinfo{author}{Johnell, O.},
  \bibinfo{author}{Od{\'e}n, A.}, \bibinfo{author}{Johansson, H.} \&
  \bibinfo{author}{McCloskey, E.}
\newblock \bibinfo{title}{{FRAX} and the assessment of fracture probability in
  men and women from the {UK}}.
\newblock \emph{\bibinfo{journal}{Osteoporos. Int.}}
  \textbf{\bibinfo{volume}{19}}, \bibinfo{pages}{385--397}
  (\bibinfo{year}{2008}).

\bibitem{goff2014pce}
\bibinfo{author}{Goff, D.~C., Jr} \emph{et~al.}
\newblock \bibinfo{title}{2013 {ACC/AHA} guideline on the assessment of
  cardiovascular risk: a report of the {American College of Cardiology/American
  Heart Association Task Force on Practice Guidelines}}.
\newblock \emph{\bibinfo{journal}{Circulation}} \textbf{\bibinfo{volume}{129}},
  \bibinfo{pages}{S49--S73} (\bibinfo{year}{2014}).

\bibitem{lu2020cxrlc}
\bibinfo{author}{Lu, M.~T.}, \bibinfo{author}{Raghu, V.~K.},
  \bibinfo{author}{Mayrhofer, T.}, \bibinfo{author}{Aerts, H. J. W.~L.} \&
  \bibinfo{author}{Hoffmann, U.}
\newblock \bibinfo{title}{Deep learning using chest radiographs to identify
  high-risk smokers for lung cancer screening computed tomography: development
  and validation of a prediction model}.
\newblock \emph{\bibinfo{journal}{Ann. Intern. Med.}}
  \textbf{\bibinfo{volume}{173}}, \bibinfo{pages}{704--713}
  (\bibinfo{year}{2020}).

\bibitem{kamel2021cac}
\bibinfo{author}{Kamel, P.~I.}, \bibinfo{author}{Yi, P.~H.},
  \bibinfo{author}{Sair, H.~I.} \& \bibinfo{author}{Lin, C.~T.}
\newblock \bibinfo{title}{Prediction of coronary artery calcium and
  cardiovascular risk on chest radiographs using deep learning}.
\newblock \emph{\bibinfo{journal}{Radiol. Cardiothorac. Imaging}}
  \textbf{\bibinfo{volume}{3}}, \bibinfo{pages}{e200486}
  (\bibinfo{year}{2021}).

\bibitem{jang2022osteo}
\bibinfo{author}{Jang, M.} \emph{et~al.}
\newblock \bibinfo{title}{Opportunistic osteoporosis screening using chest
  radiographs with deep learning: development and external validation with a
  cohort dataset}.
\newblock \emph{\bibinfo{journal}{J. Bone Miner. Res.}}
  \textbf{\bibinfo{volume}{37}}, \bibinfo{pages}{369--377}
  (\bibinfo{year}{2022}).

\bibitem{kim2026opportunistic}
\bibinfo{author}{Kim, Y.} \emph{et~al.}
\newblock \bibinfo{title}{Opportunistic risk assessment of major osteoporotic
  fractures from routine chest radiographs using deep learning}.
\newblock \emph{\bibinfo{journal}{NEJM AI}} \textbf{\bibinfo{volume}{3}},
  \bibinfo{pages}{AIoa2600590} (\bibinfo{year}{2026}).

\bibitem{aldrich2019uspstf}
\bibinfo{author}{Aldrich, M.~C.} \emph{et~al.}
\newblock \bibinfo{title}{Evaluation of {USPSTF} lung cancer screening
  guidelines among {African} {American} adult smokers}.
\newblock \emph{\bibinfo{journal}{JAMA Oncol.}} \textbf{\bibinfo{volume}{5}},
  \bibinfo{pages}{1318--1324} (\bibinfo{year}{2019}).

\bibitem{kiebzak2002men}
\bibinfo{author}{Kiebzak, G.~M.} \emph{et~al.}
\newblock \bibinfo{title}{Undertreatment of osteoporosis in men with hip
  fracture}.
\newblock \emph{\bibinfo{journal}{Arch. Intern. Med.}}
  \textbf{\bibinfo{volume}{162}}, \bibinfo{pages}{2217--2222}
  (\bibinfo{year}{2002}).

\bibitem{attia2019ecg}
\bibinfo{author}{Attia, Z.~I.} \emph{et~al.}
\newblock \bibinfo{title}{Screening for cardiac contractile dysfunction using
  an artificial intelligence-enabled electrocardiogram}.
\newblock \emph{\bibinfo{journal}{Nat. Med.}} \textbf{\bibinfo{volume}{25}},
  \bibinfo{pages}{70--74} (\bibinfo{year}{2019}).

\bibitem{poterucha2025echonext}
\bibinfo{author}{Poterucha, T.~J.} \emph{et~al.}
\newblock \bibinfo{title}{Detecting structural heart disease from
  electrocardiograms using {AI}}.
\newblock \emph{\bibinfo{journal}{Nature}} \textbf{\bibinfo{volume}{644}},
  \bibinfo{pages}{221--230} (\bibinfo{year}{2025}).

\bibitem{medeiros2019oct}
\bibinfo{author}{Medeiros, F.~A.}, \bibinfo{author}{Jammal, A.~A.} \&
  \bibinfo{author}{Thompson, A.~C.}
\newblock \bibinfo{title}{From machine to machine: an {OCT}-trained deep
  learning algorithm for objective quantification of glaucomatous damage in
  fundus photographs}.
\newblock \emph{\bibinfo{journal}{Ophthalmology}}
  \textbf{\bibinfo{volume}{126}}, \bibinfo{pages}{513--521}
  (\bibinfo{year}{2019}).

\bibitem{ueda2024spirometry}
\bibinfo{author}{Ueda, D.} \emph{et~al.}
\newblock \bibinfo{title}{A deep learning-based model to estimate pulmonary
  function from chest {X}-rays: multi-institutional model development and
  validation study in {Japan}}.
\newblock \emph{\bibinfo{journal}{Lancet Digit. Health}}
  \textbf{\bibinfo{volume}{6}}, \bibinfo{pages}{e580--e588}
  (\bibinfo{year}{2024}).

\bibitem{wang2017chestxray8}
\bibinfo{author}{Wang, X.} \emph{et~al.}
\newblock \bibinfo{title}{{ChestX-ray8}: hospital-scale chest {X}-ray database
  and benchmarks on weakly-supervised classification and localization of common
  thorax diseases}.
\newblock \emph{\bibinfo{journal}{Proc. IEEE Conf. Comput. Vis. Pattern
  Recognit.}} \bibinfo{pages}{3462--3471} (\bibinfo{year}{2017}).

\bibitem{agatston1990cac}
\bibinfo{author}{Agatston, A.~S.} \emph{et~al.}
\newblock \bibinfo{title}{Quantification of coronary artery calcium using
  ultrafast computed tomography}.
\newblock \emph{\bibinfo{journal}{J. Am. Coll. Cardiol.}}
  \textbf{\bibinfo{volume}{15}}, \bibinfo{pages}{827--832}
  (\bibinfo{year}{1990}).

\bibitem{grundy2019cholesterol}
\bibinfo{author}{Grundy, S.~M.} \emph{et~al.}
\newblock \bibinfo{title}{2018 {AHA}\slash {ACC}\slash {AACVPR}\slash
  {AAPA}\slash {ABC}\slash {ACPM}\slash {ADA}\slash {AGS}\slash {APhA}\slash
  {ASPC}\slash {NLA}\slash {PCNA} guideline on the management of blood
  cholesterol: a report of the {American College of Cardiology/American Heart
  Association} task force on clinical practice guidelines}.
\newblock \emph{\bibinfo{journal}{Circulation}} \textbf{\bibinfo{volume}{139}},
  \bibinfo{pages}{e1082--e1143} (\bibinfo{year}{2019}).

\bibitem{who1994osteoporosis}
\bibinfo{author}{{WHO Study Group}}.
\newblock \bibinfo{title}{Assessment of fracture risk and its application to
  screening for postmenopausal osteoporosis. {Report of a WHO Study Group}}.
\newblock \emph{\bibinfo{journal}{World Health Organ. Tech. Rep. Ser.}}
  \textbf{\bibinfo{volume}{843}}, \bibinfo{pages}{1--129}
  (\bibinfo{year}{1994}).

\bibitem{schousboe2013iscd}
\bibinfo{author}{Schousboe, J.~T.}, \bibinfo{author}{Shepherd, J.~A.},
  \bibinfo{author}{Bilezikian, J.~P.} \& \bibinfo{author}{Baim, S.}
\newblock \bibinfo{title}{Executive summary of the 2013 {International Society
  for Clinical Densitometry} position development conference on bone
  densitometry}.
\newblock \emph{\bibinfo{journal}{J. Clin. Densitom.}}
  \textbf{\bibinfo{volume}{16}}, \bibinfo{pages}{455--466}
  (\bibinfo{year}{2013}).

\end{thebibliography}

\onecolumn
\appendix
\setcounter{secnumdepth}{1}
\renewcommand{\thesection}{\Alph{section}}
\section{Methods details}\label{app:methods}

\subsection{Endpoints}

\paragraph{Lung cancer risk and detection.} Incident lung cancer risk was assessed in cancer-free participants followed from a baseline radiograph. The SNUH cohort included cancers diagnosed $>30$ days post-CT ($n = 19,595 / 319$ events). NLST ($n = 5,150 / 207$) and PLCO set 2 ($n = 11,155 / 442$) used trial-adjudicated incident lung cancer from baseline screening radiographs. MIMIC-CXR linked to MIMIC-IV used health-record-confirmed lung cancer diagnosed $>90$ days after the radiograph ($n = 29,286 / 294$). Digitised screen-film radiographs in NLST and PLCO underwent a fixed, outcome-blinded polarity correction and histogram matching to an SNUH reference, chosen before trial test scoring (Supplementary Note~3). Prevalent lung cancer detection evaluated confirmed malignancy at the index examination in SNUH ($n = 21,357 / 1,468$), MIMIC ($n = 32,833 / 764$) and Kosin. Kosin held $12,237$ radiographs (Canon, Kodak and Dongkang detectors) from $12,200$ patients, of whom $2,750$ had confirmed lung cancer, $450$ benign pulmonary nodules and $9,000$ CT-verified normal radiographs. All patients were scored without a split, using a frozen standalone inference bundle, as malignant versus rest (the reported comparison), malignant versus normal and malignant versus benign nodule.

\paragraph{Cardiovascular endpoints.} Incident ASCVD events (myocardial infarction, ischaemic or haemorrhagic stroke or coronary revascularisation) were evaluated in SNUH adults aged 40 to 79 years without prior ASCVD, excluding events in the first 30 days ($n = 31,925 / 689$), and in MIMIC patients with follow-up from emergency, inpatient or outpatient care ($n = 20,348 / 770$). Coronary artery calcium was scored quantitatively on CT in routine clinical care (Agatston\cite{agatston1990cac}), and the recorded scores were evaluated at two guideline cut-points\cite{grundy2019cholesterol,arnett2019prevention}, any calcium ($>0$), whose absence can support deferring statin therapy in adults at intermediate risk, and a score of 100 or more. A score above 400 and the mean over the three thresholds were used only in the confirmatory tests at Hospital A and in the Supplementary Information. Both cut-points were evaluated in SNUH test patients after removal of those shared with training ($n = 278$), at Hospital A ($n = 4,247$) and at Hospital C ($n = 972$; Supplementary Note~3). Preventive treatments such as statins were recorded but not used in the analyses.

\paragraph{Skeletal endpoints.} The osteoporosis detection endpoint was densitometric, a lowest dual-energy X-ray absorptiometry (DXA) $T$-score of $-2.5$ or less across lumbar spine (L1-L4), femoral neck and total hip, measured within 30 days of the radiograph. This World Health Organization threshold\cite{who1994osteoporosis} was applied to all adults as pre-specified, whereas the International Society for Clinical Densitometry applies it to postmenopausal women and men aged 50 years or older\cite{schousboe2013iscd}. Menopausal status was not recorded in any cohort. Osteoporosis was evaluated in adults at SNUH ($n = 5,261$), Hospital A ($n = 78,018$) and Hospital B ($n = 9,398$). Incident major osteoporotic fracture was a spine, hip, humerus or distal radius fracture more than 90 days after the radiograph in treatment-naive cohorts\cite{kim2026opportunistic}. It was evaluated at SNUH ($n = 4,052 / 109$), Hospital A ($n = 88,810 / 946$; institutional release without the 90-day exclusion or treatment censoring, Supplementary Note~3) and Hospital B ($n = 9,842 / 220$) and in MIMIC patients aged $\ge 50$ years ($n = 24,257 / 894$; events within 90 days retained, as at Hospital A). At Hospital B, 145 of the 365 recorded fractures ($39.7\%$) occurred within the first year and could have been present at the time of the index radiograph, so patients with a fracture or censoring in that year were excluded; all $11,849$ patients are reported in Extended Data Table~\ref{tab:ed_external} and remain in the pre-specified pooled test.

\paragraph{Finding-level benchmarks.} Secondary benchmarks evaluated 68 findings labelled from CT reports paired within a 1-day interval in SNUH ($13,513$ radiographs) and within 24 hours in MIMIC ($4,520$ radiographs), namely every finding label with at least 30 positives in both cohorts. Prediction rules were fitted on SNUH training radiographs and applied unchanged to MIMIC. Each finding was assigned to one of three tiers by how the clinical radiograph report records a finding that CT shows, namely explicitly reported (named specifically), under-reported (omitted or folded into a non-specific description) or radiographically occult (beyond the resolution or contrast of the radiograph). Among radiograph-CT pairs whose CT report named a finding, the radiograph report capture rate is the share whose radiograph report, labelled with the same labeller, also named it. Its medians across the three tiers were 28.2\%, 4.2\% and 0.2\% in $146,369$ SNUH training pairs (one radiograph per CT study with a stored report) and 42.8\%, 10.1\% and 0.0\% in the $4,520$ MIMIC pairs. A rule fixed before the rates were computed moved a finding only when its rate contradicted its tier in both cohorts (below 20\% for explicitly reported, at least 50\% for under-reported and at least 10\% for radiographically occult), and it moved one finding, lobar or segmental atelectasis (5.1\% and 18.7\%), to under-reported. The rate cannot separate a finding that was visible but omitted from one that was not visible, so the boundary between under-reported and radiographically occult rests on clinical judgement. On VinDr-CXR, multi-label linear prediction rules were fitted on the official training split and evaluated across the 18 radiologist-annotated findings on the official $3,000$-radiograph test split. These results were reported apart from the radiograph report tiers because this reference is a reading of the radiograph rather than CT. A low-dose CT comparison is in Supplementary Table~4.

\subsection{Local adaptation}

Local adaptation split each centrally scored external cohort, and Kosin at its site, once by patient into a local fitting pool and an untouched test set (Supplementary Data~3). PLCO used set 1 for fitting and set 2 for testing, Hospital A bone density and fracture a 30\% test partition, and all other cohorts 50\% splits. Every model received the same prevalence-matched draws, from the smallest sample size for each task (25 to 1,000 patients) to the full pool (repeated-draw counts in Supplementary Note~5), to refit L2-logistic or Cox prediction rules on frozen features. Curves averaged three seeds, and each LUCAS-Tri seed was compared with the same-numbered CXR-Report seed.

\subsection{Use of large language models}

Secondary finding labels were extracted from the findings and impression sections of chest CT reports by a public CT-report labeller built on chest2vec and trained on revised CT-RATE reports for 137 chest-imaging labels\cite{chest2vec_labeler}, run locally on each sentence. A finding was positive when any sentence of the report gave it a probability of at least 0.5. Clinical outcomes, DXA $T$-scores and Agatston scores did not use language-model extraction and were recorded in routine care or by the trials before, and independently of, the models. Large language model assistance (Claude Opus 5.5, Anthropic; GPT-6.2, OpenAI) was used for writing, reviewing and testing code, text editing and formatting. The authors reviewed all code and verified all scientific claims, statistical outputs and text.

\clearpage
\section{Extended Data}\label{app:ed}
\setcounter{figure}{0}
\setcounter{table}{0}
\renewcommand{\figurename}{Extended Data Fig.}
\renewcommand{\tablename}{Extended Data Table}
\renewcommand{\theHfigure}{ed.\arabic{figure}}
\renewcommand{\theHtable}{ed.\arabic{table}}

\begin{table}[!ht]
\caption{\textbf{Development, external validation and reader-control cohorts.} Counts are unique patients (one radiograph per patient) unless noted as films. Task cohorts within SNUH, MIMIC, Hospital A and Hospital B draw from overlapping institutional archives and are not summed across tasks. Prediction rules were fitted once on SNUH rule-fitting patients (training split; training and validation for coronary artery calcium) and applied unchanged to internal and external test cohorts (official split for VinDr-CXR). Hospital B fracture excludes the first year after the radiograph (all 11,849 patients, 365 events, in Extended Data Table~\ref{tab:ed_external}). Years, radiograph dates (trial enrolment for NLST and PLCO). CXR, chest radiograph; DXA, dual-energy X-ray absorptiometry; EMR, electronic medical record; LDCT, low-dose CT; MOF, major osteoporotic fracture; RCT, randomised controlled trial.}
\label{tab:ed_cohorts}
\scriptsize
\renewcommand{\arraystretch}{0.86}
\setlength{\tabcolsep}{2.5pt}
\begin{tabular}{@{}>{\raggedright\arraybackslash}p{0.23\textwidth}>{\raggedright\arraybackslash}p{0.25\textwidth}r>{\raggedright\arraybackslash}p{0.16\textwidth}>{\raggedright\arraybackslash}p{0.21\textwidth}@{}}
\toprule
Cohort (country) & Task / corpus & $N$ & Events / positives & Reference standard \\
\midrule
SNUH, pretrain (South Korea) & Paired CXR-CT ($\le 1$ d) & 167,427 films & 146,624 CTs & 3D CT + CT report vs CXR report \\
 & Scale control (1st CXR) & 1,340,545 films & 1,338,786 patients & Radiograph report \\
\addlinespace[0.8pt]
SNUH, rule fitting (South Korea) & Lung cancer risk & 176,815 & 2,494 & Incident lung cancer ($>$\,30\,d) \\
 & Lung cancer detection & 188,811 & 9,422 & Confirmed lung cancer ($\le$\,30\,d) \\
 & ASCVD event risk & 156,262 & 3,624 & Incident ASCVD event \\
 & Coronary artery calcium detection & 1,389 films & 575 / 322 & CT Agatston $>0$ / $\geq 100$ \\
 & Bone density (DXA) & 14,331 & 2,230 / 8,268 & DXA $T \le -2.5$ / $\le -1.0$ \\
 & Fracture risk & 21,444 & 509 & Incident MOF ($>$\,90\,d) \\
\addlinespace[0.8pt]
SNUH, internal (South Korea) & Lung cancer risk & 19,595 & 319 & Incident lung cancer ($>$\,30\,d) \\
 & Lung cancer detection & 21,357 & 1,468 & Confirmed lung cancer ($\le$\,30\,d) \\
 & ASCVD event risk & 31,925 & 689 & Incident ASCVD event \\
 & Coronary artery calcium detection & 278 & 118 / 75 & CT Agatston $>0$ / $\geq 100$ \\
 & Bone density (DXA) & 5,261 & 810 / 3,062 & DXA $T \le -2.5$ / $\le -1.0$ \\
 & Fracture risk & 4,052 & 109 & Incident MOF ($>$\,90\,d) \\
 & 68 CT findings (LDCT / all) & 7,604 / 13,513 films & By finding & Paired $\le 1$-d CT report \\
\addlinespace[0.8pt]
NLST, RCT (USA), 2002-2004 & Lung cancer risk & 5,150 & 207 & Adjudicated incident lung cancer \\
PLCO set 2, RCT (USA), 1993-2001 & Lung cancer risk & 11,155 & 442 & Adjudicated incident lung cancer \\
\addlinespace[0.8pt]
MIMIC, external (USA), 2011-2016 & Lung cancer risk & 29,286 & 294 & EMR incident lung cancer ($>$\,90\,d) \\
 & Lung cancer detection & 32,833 & 764 & EMR lung cancer at index CXR \\
 & ASCVD event risk & 20,348 & 770 & Incident ASCVD event \\
 & Fracture risk & 24,257 & 894 & Incident MOF (age $\ge 50$) \\
 & 68 CT findings & 4,520 films & By finding & Paired $\le 24$-h CT report \\
\addlinespace[0.8pt]
Hospital A (South Korea), 2003-2022 & Coronary artery calcium detection, 2020-2022 & 4,247 & 2,107 / 1,032 & CT Agatston $>0$ / $\geq 100$ \\
 & Bone density (DXA) & 78,018 & 10,531 / 37,852 & DXA $T \le -2.5$ / $\le -1.0$ \\
 & Fracture risk & 88,810 & 946 & Incident MOF (no treatment censoring) \\
\addlinespace[0.8pt]
Hospital B (South Korea), 2010-2019 & Bone density (DXA) & 9,398 & 2,897 / 6,995 & DXA $T \le -2.5$ / $\le -1.0$ \\
 & Fracture risk & 9,842 & 220 & Incident MOF ($>1$ y, treatment-naive) \\
\addlinespace[0.8pt]
Hospital C (South Korea), 2018-2020 & Coronary artery calcium detection & 972 & 440 / 154 & CT Agatston $>0$ / $\geq 100$ \\
Kosin, safe-zone (South Korea) & Lung cancer detection & 12,200 & 2,750 (450 benign) & Biopsy cancer vs benign/CT-normal \\
\addlinespace[0.8pt]
VinDr-CXR (Vietnam) & 18 reader findings & 3,000 films & By finding & Consensus reading of radiograph \\
\bottomrule
\end{tabular}
\end{table}

\clearpage

\begin{table}[p]
\caption{\textbf{LUCAS-Tri passed all seven pre-specified external confirmatory tests against CXR-Report in the primary common-effect analysis.} CAC, coronary artery calcium at the stated Agatston score threshold. Three-seed mean LUCAS-Tri (LUCAS) versus matched CXR-Report (CXR-Rep); pre-specified analysis plan (Supplementary Note~1). $N$, patients; $k$, number of pooled external cohorts; NA, not applicable. Common $\Delta$, common-effect inverse-variance pooled difference in AUROC or Harrell's $C$ with normal-approximation 95\% CI. LUCAS and CXR-Rep are pooled absolute values, pooled separately from the paired differences, so their difference can differ from Common $\Delta$. Holm $P$, two-sided $P$ after Holm step-down adjustment over the seven tests. Seed+pt, sensitivity 95\% CI adding across-seed training variance to patient-sampling variance. REML HK, restricted maximum-likelihood random-effects pooling with Hartung-Knapp 95\% CI and $I^2$ heterogeneity (Methods). $H_2$ includes all 11,849 Hospital B patients, as pre-specified.}
\label{tab:ed_confirmatory}
\scriptsize
\setlength{\tabcolsep}{2pt}
\begin{tabular}{@{}l>{\raggedright\arraybackslash}p{0.25\textwidth}rrccccc@{}}
\toprule
ID & External endpoint (cohorts) & $N$ / events & LUCAS & CXR-Rep & Common $\Delta$ (95\% CI) & Holm $P$ & Seed+pt 95\% CI & REML HK $\Delta$ (95\% CI; $I^2$) \\
\midrule
$H_1$ & Lung cancer risk, $C$ (NLST, PLCO set 2, MIMIC; $k=3$) & 45,591 / 943 & 0.759 & 0.708 & $+0.050$ ($+0.040, +0.060$) & $<0.001$ & $+0.034, +0.060$ & $+0.048$ ($+0.010, +0.086$; 65\%) \\
$H_2$ & Fracture risk (major osteoporotic fracture), $C$ (Hospital A, Hospital B, MIMIC; $k=3$) & 124,916 / 2,205 & 0.802 & 0.775 & $+0.023$ ($+0.018, +0.027$) & $<0.001$ & $+0.018, +0.030$ & $+0.023$ ($-0.006, +0.052$; 86\%) \\
$H_{3\text{a}}$ & CAC $>0$, AUROC (Hospital A; $k=1$) & 4,247 / 2,107 & 0.783 & 0.735 & $+0.049$ ($+0.042, +0.055$) & $<0.001$ & $+0.023, +0.074$ & NA \\
$H_{3\text{b}}$ & CAC $\geq 100$, AUROC (Hospital A; $k=1$) & 4,247 / 1,032 & 0.802 & 0.747 & $+0.055$ ($+0.047, +0.064$) & $<0.001$ & $+0.025, +0.086$ & NA \\
$H_{3\text{c}}$ & CAC $>400$, AUROC (Hospital A; $k=1$) & 4,247 / 456 & 0.830 & 0.747 & $+0.083$ ($+0.069, +0.097$) & $<0.001$ & $+0.028, +0.138$ & NA \\
$H_{3\text{d}}$ & CAC, mean of three thresholds, AUROC (Hospital A; $k=1$) & 4,247 / NA & 0.805 & 0.743 & $+0.062$ ($+0.055, +0.070$) & $<0.001$ & $+0.027, +0.098$ & NA \\
$H_4$ & Osteoporosis detection, $T \le -2.5$, AUROC (Hospital A, Hospital B; $k=2$) & 87,416 / 13,428 & 0.921 & 0.882 & $+0.040$ ($+0.038, +0.041$) & $<0.001$ & $+0.035, +0.050$ & $+0.048$ ($-0.091, +0.187$; 99\%) \\
\bottomrule
\end{tabular}
\end{table}
\clearpage

\begin{table}[p]
\caption{\textbf{LUCAS-Tri versus CXR-Report across external clinical cohorts.} CAC, coronary artery calcium at the stated Agatston score threshold. Three-seed mean LUCAS-Tri (LUCAS) versus CXR-Report (Base), with VinDr-CXR rules fitted on its official training split; $q$, Benjamini-Hochberg-adjusted $P$ (all models in Supplementary Data~1). Hospital A coronary artery calcium rows are $H_{3\text{a}}$ and $H_{3\text{b}}$ in Extended Data Table~\ref{tab:ed_confirmatory}. $^{\ddagger}$First year after the radiograph excluded (Methods); all $11,849$ patients, $\Delta$ $+0.012$ ($+0.004, +0.020$). Kosin CI and $P$ were computed on site. $^{\S}$Two entries recorded as different patients had an identical radiograph; both were kept. $N$, patients unless films are stated. Paired $\Delta$, difference in AUROC or $C$ with 95\% CI from 1,000 shared bootstrap resamples (2,000 for CAC); $P$, two-sided. Fracture risk, major osteoporotic fracture.}
\label{tab:ed_external}
\scriptsize
\setlength{\tabcolsep}{2.0pt}\renewcommand{\arraystretch}{0.94}
\begin{tabular}{@{}>{\raggedright\arraybackslash}p{0.13\textwidth}>{\raggedright\arraybackslash}p{0.27\textwidth}rrccc@{}}
\toprule
Cohort & Task & $N$ / events & LUCAS & Base & Paired $\Delta$ (95\% CI) & $P$ / $q$ \\
\midrule
\multicolumn{7}{@{}l}{\textbf{SNUH prediction rules applied unchanged}} \\
NLST & Lung cancer risk ($C$) & 5,150 / 207 & 0.697 & 0.667 & $+0.030$ ($+0.010, +0.051$) & $q = 0.003$ \\
PLCO set 2 & Lung cancer risk ($C$) & 11,155 / 442 & 0.739 & 0.690 & $+0.049$ ($+0.033, +0.065$) & $q < 0.001$ \\
MIMIC & Lung cancer risk ($C$) & 29,286 / 294 & 0.818 & 0.756 & $+0.062$ ($+0.047, +0.078$) & $q < 0.001$ \\
MIMIC & Lung cancer detection (AUROC) & 32,833 / 764 & 0.927 & 0.899 & $+0.028$ ($+0.022, +0.035$) & $q < 0.001$ \\
Kosin (site-run) & Lung cancer detection (AUROC) & 12,200 / 2,750 & 0.976 & 0.968 & $+0.009$ ($+0.007, +0.011$) & $P < 0.001$ \\
MIMIC & ASCVD event risk ($C$) & 20,348 / 770 & 0.678 & 0.654 & $+0.024$ ($+0.014, +0.033$) & $q < 0.001$ \\
Hospital C$^{\S}$ & CAC $>0$ (AUROC) & 972 / 440 & 0.793 & 0.749 & $+0.043$ ($+0.029, +0.058$) & $q < 0.001$ \\
Hospital C$^{\S}$ & CAC $\geq 100$ (AUROC) & 972 / 154 & 0.781 & 0.740 & $+0.041$ ($+0.019, +0.062$) & $q < 0.001$ \\
Hospital A & Osteoporosis detection, $T \le -2.5$ (AUROC) & 78,018 / 10,531 & 0.927 & 0.890 & $+0.037$ ($+0.035, +0.039$) & $q < 0.001$ \\
Hospital B & Osteoporosis detection, $T \le -2.5$ (AUROC) & 9,398 / 2,897 & 0.868 & 0.809 & $+0.059$ ($+0.055, +0.063$) & $q < 0.001$ \\
Hospital A & Fracture risk ($C$) & 88,810 / 946 & 0.833 & 0.811 & $+0.022$ ($+0.017, +0.028$) & $q < 0.001$ \\
Hospital B & Fracture risk ($C$)$^{\ddagger}$ & 9,842 / 220 & 0.827 & 0.793 & $+0.034$ ($+0.024, +0.044$) & $q < 0.001$ \\
MIMIC & Fracture risk ($C$) & 24,257 / 894 & 0.729 & 0.694 & $+0.035$ ($+0.026, +0.044$) & $q < 0.001$ \\
VinDr-CXR (reader labels) & 18 reader findings (AUROC) & 3,000 films & 0.903 & 0.911 & $-0.007$ ($-0.013, -0.001$) & $P = 0.024$ \\
\bottomrule
\end{tabular}
\end{table}
\clearpage

\begin{table}[p]
\caption{\textbf{The advantage of LUCAS-Tri over CXR-Report persists after excluding early events and after adjustment for age and sex.} In Part B, Hospital B fracture includes all patients. LUCAS and CXR-Rep, three-seed mean $C$ of LUCAS-Tri and CXR-Report, alone (Part A) or, for risk prediction tasks, each added to age, age squared and sex in 5-fold cross-fitted Cox models (Part B); Ref., age and sex alone. Part A excludes patients with an event or censoring within the stated interval of the radiograph; MIMIC lung cancer risk already excludes the first 90 days. Fracture, major osteoporotic fracture. Paired $\Delta$, LUCAS $-$ CXR-Rep with 95\% CI from 1,000 shared patient bootstrap resamples. $N$, patients. -, not applicable.}
\label{tab:ed_sensitivity}
\scriptsize
\setlength{\tabcolsep}{4pt}\renewcommand{\arraystretch}{0.95}
\begin{tabular}{@{}>{\raggedright\arraybackslash}p{2.2cm}>{\raggedright\arraybackslash}p{5.0cm}rcccc@{}}
\toprule
Cohort & Endpoint & $N$ / events & LUCAS & CXR-Rep & Ref. & Paired $\Delta$ (95\% CI) \\
\midrule
\multicolumn{7}{@{}l}{\textbf{Part A: Early events excluded (interval after the radiograph)}} \\
NLST & Lung cancer risk ($C$), 1 y & 5,072 / 163 & 0.653 & 0.621 & - & $+0.033$ ($+0.008, +0.057$) \\
NLST & Lung cancer risk ($C$), 2 y & 4,984 / 132 & 0.657 & 0.627 & - & $+0.030$ ($+0.001, +0.058$) \\
PLCO set 2 & Lung cancer risk ($C$), 1 y & 11,044 / 381 & 0.714 & 0.659 & - & $+0.055$ ($+0.036, +0.073$) \\
PLCO set 2 & Lung cancer risk ($C$), 2 y & 10,946 / 346 & 0.714 & 0.669 & - & $+0.045$ ($+0.026, +0.065$) \\
MIMIC & Lung cancer risk ($C$), 1 y & 18,022 / 205 & 0.764 & 0.702 & - & $+0.062$ ($+0.041, +0.084$) \\
MIMIC & Lung cancer risk ($C$), 2 y & 14,477 / 150 & 0.734 & 0.673 & - & $+0.061$ ($+0.033, +0.089$) \\
MIMIC & ASCVD event risk ($C$), 1 y & 11,957 / 549 & 0.680 & 0.647 & - & $+0.033$ ($+0.022, +0.044$) \\
MIMIC & Fracture risk ($C$), 90 d & 20,027 / 798 & 0.732 & 0.696 & - & $+0.035$ ($+0.027, +0.044$) \\
MIMIC & Fracture risk ($C$), 1 y & 14,705 / 625 & 0.740 & 0.696 & - & $+0.044$ ($+0.034, +0.053$) \\
Hospital A & Fracture risk ($C$), 90 d & 74,301 / 675 & 0.830 & 0.800 & - & $+0.029$ ($+0.022, +0.037$) \\
Hospital A & Fracture risk ($C$), 1 y & 64,028 / 500 & 0.803 & 0.778 & - & $+0.025$ ($+0.015, +0.034$) \\
Hospital B & Fracture risk ($C$), 90 d & 10,512 / 344 & 0.826 & 0.814 & - & $+0.012$ ($+0.003, +0.021$) \\
Hospital B & Fracture risk ($C$), 1 y & 9,842 / 220 & 0.827 & 0.793 & - & $+0.034$ ($+0.024, +0.044$) \\
\midrule
\multicolumn{7}{@{}l}{\textbf{Part B: Risk prediction tasks, each model combined with age and sex}} \\
NLST & Lung cancer risk ($C$) & 4,891 / 202 & 0.701 & 0.680 & 0.600 & $+0.021$ ($+0.005, +0.038$) \\
PLCO set 2 & Lung cancer risk ($C$) & 11,155 / 442 & 0.743 & 0.704 & 0.626 & $+0.039$ ($+0.026, +0.054$) \\
MIMIC & Lung cancer risk ($C$) & 29,286 / 294 & 0.821 & 0.771 & 0.656 & $+0.050$ ($+0.035, +0.065$) \\
MIMIC & ASCVD event risk ($C$) & 20,348 / 770 & 0.677 & 0.662 & 0.637 & $+0.015$ ($+0.008, +0.022$) \\
MIMIC & Fracture risk ($C$) & 24,257 / 894 & 0.729 & 0.694 & 0.641 & $+0.035$ ($+0.027, +0.044$) \\
Hospital A & Fracture risk ($C$) & 88,810 / 946 & 0.833 & 0.815 & 0.777 & $+0.018$ ($+0.013, +0.024$) \\
Hospital B & Fracture risk ($C$) & 11,849 / 365 & 0.837 & 0.820 & 0.737 & $+0.017$ ($+0.009, +0.025$) \\
\bottomrule
\end{tabular}
\end{table}
\clearpage
\begin{table}[p]
\caption{\textbf{LUCAS-Tri remains above CXR-Report in patients aged 50 years or older.} LUCAS and CXR-Rep, three-seed means of LUCAS-Tri and CXR-Report; Paired $\Delta$, LUCAS $-$ CXR-Rep with 95\% CI from 1,000 shared patient bootstrap resamples. At the age threshold for $T$-score classification\cite{schousboe2013iscd}, unadjusted and, for fracture, combined with age, age squared and sex. Ref., age and sex alone. Hospital B fracture includes all patients. -, not applicable.}
\label{tab:ed_sensitivity2}
\scriptsize
\setlength{\tabcolsep}{4pt}\renewcommand{\arraystretch}{0.95}
\begin{tabular}{@{}>{\raggedright\arraybackslash}p{2.2cm}>{\raggedright\arraybackslash}p{5.0cm}rcccc@{}}
\toprule
Cohort & Endpoint & $N$ / events & LUCAS & CXR-Rep & Ref. & Paired $\Delta$ (95\% CI) \\
\midrule
\multicolumn{7}{@{}l}{\textbf{Skeletal tasks, patients aged 50 years or older}} \\
Hospital A & Osteoporosis detection (AUROC) & 54,020 / 10,073 & 0.906 & 0.864 & - & $+0.043$ ($+0.041, +0.044$) \\
Hospital B & Osteoporosis detection (AUROC) & 7,034 / 2,744 & 0.832 & 0.770 & - & $+0.062$ ($+0.057, +0.066$) \\
Hospital A & Fracture risk ($C$) & 58,990 / 880 & 0.812 & 0.788 & - & $+0.024$ ($+0.018, +0.031$) \\
Hospital A & Fracture risk ($C$), + age and sex & 58,990 / 880 & 0.812 & 0.792 & 0.744 & $+0.020$ ($+0.014, +0.026$) \\
Hospital B & Fracture risk ($C$) & 8,803 / 326 & 0.801 & 0.786 & - & $+0.015$ ($+0.005, +0.024$) \\
Hospital B & Fracture risk ($C$), + age and sex & 8,803 / 326 & 0.801 & 0.783 & 0.702 & $+0.018$ ($+0.010, +0.026$) \\
\bottomrule
\end{tabular}
\end{table}

\clearpage

\begin{figure}[p]
\centering
\includegraphics[width=\linewidth]{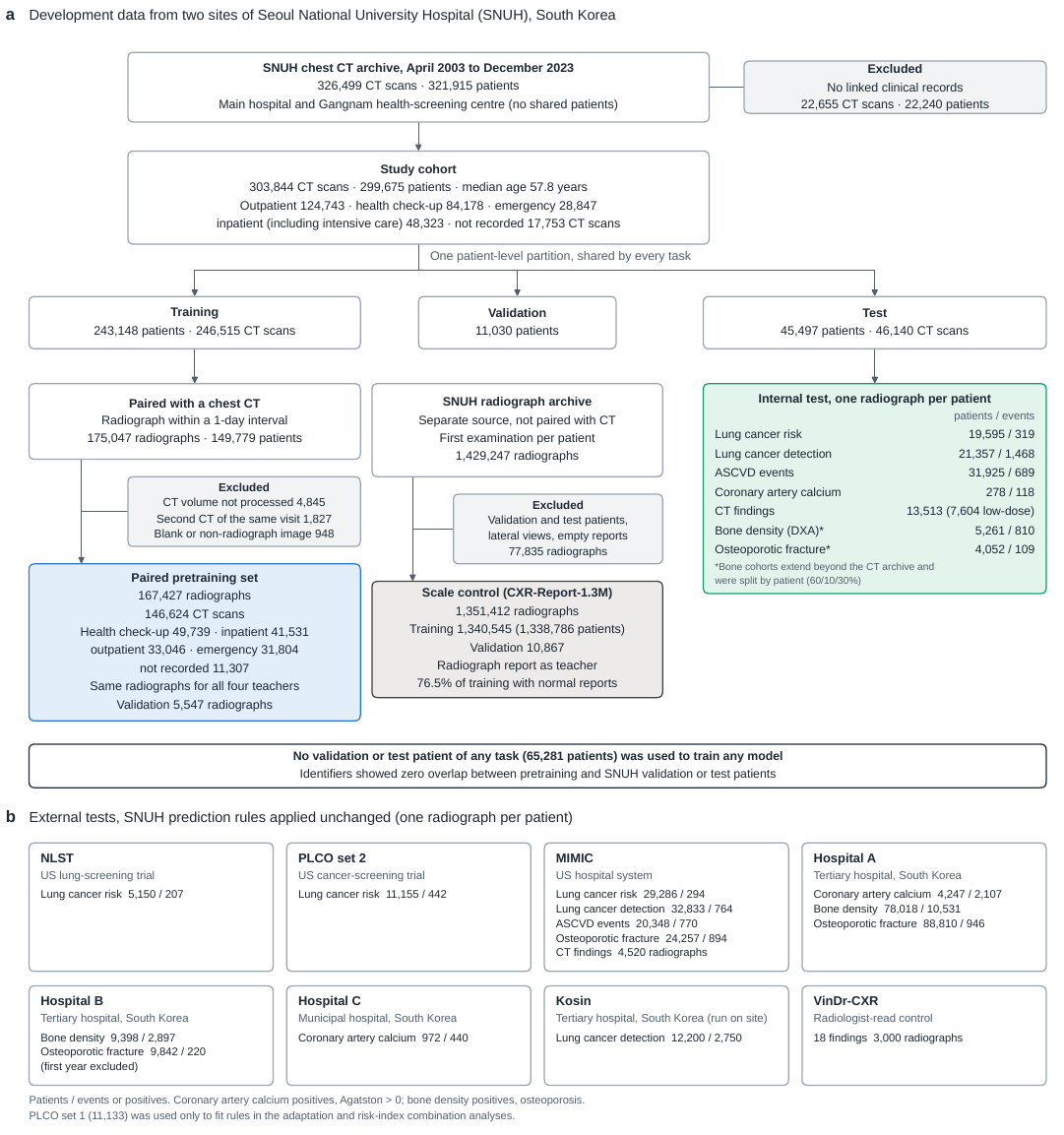}
\caption{\textbf{Development data and test cohorts.}
\textbf{a}, Construction of the SNUH development data from the tertiary hospital and its health-screening centre. Care setting was taken from the encounter type of each CT and, for health screening, from the ordering department. Validation radiographs were used to monitor training and to select checkpoints (Methods).
\textbf{b}, External test cohorts, with prediction rules fitted at SNUH applied unchanged. Counts are patients and events or positives, unless labelled as radiographs (Extended Data Table~\ref{tab:ed_cohorts}).}
\label{fig:ed_flow}
\end{figure}

\begin{figure}[p]
\centering
\includegraphics[width=\linewidth]{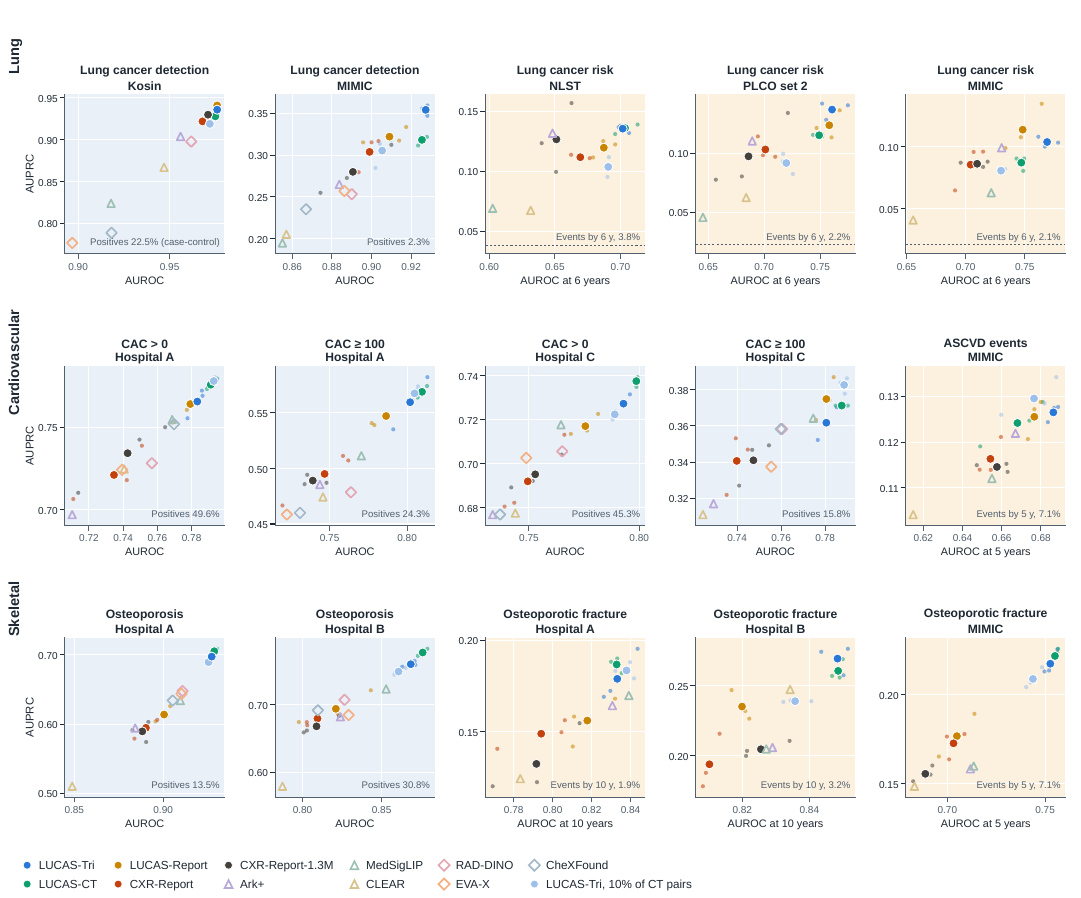}
\caption{\textbf{Discrimination and precision-recall performance of every model on the 15 external comparisons.}
Each panel plots AUPRC against AUROC for one comparison in Fig.~\ref{fig:benchmark}a; RAD-DINO, EVA-X and CheXFound are shown for the detection comparisons only. For risk prediction tasks, time-dependent AUROC and AUPRC share inverse-probability-of-censoring weights at 6 years for lung cancer risk, 10 years for fracture risk at Hospital A and Hospital B, and 5 years for ASCVD event risk and fracture risk in MIMIC (Methods), whereas Fig.~\ref{fig:benchmark}a reports Harrell's $C$-index over the whole follow-up.
Large filled marks, three-seed means of trained models; small marks, individual seeds; open marks, public models with fixed weights. Shading, detection tasks (blue) or risk prediction tasks (beige). Panels state the test-set share of positives, estimated at the horizon for future events. This share equals random-score AUPRC (dashed when within the axis) and reflects test-set assembly, not population prevalence. Axes differ between panels. Kosin supplied site-reported values without seed-level results. Values and paired differences, Supplementary Data~1 and Source Data. CAC, coronary artery calcium at the stated Agatston score threshold.}
\label{fig:ed_auprc}
\end{figure}

\begin{figure}[p]
\centering
\includegraphics[width=0.84\linewidth]{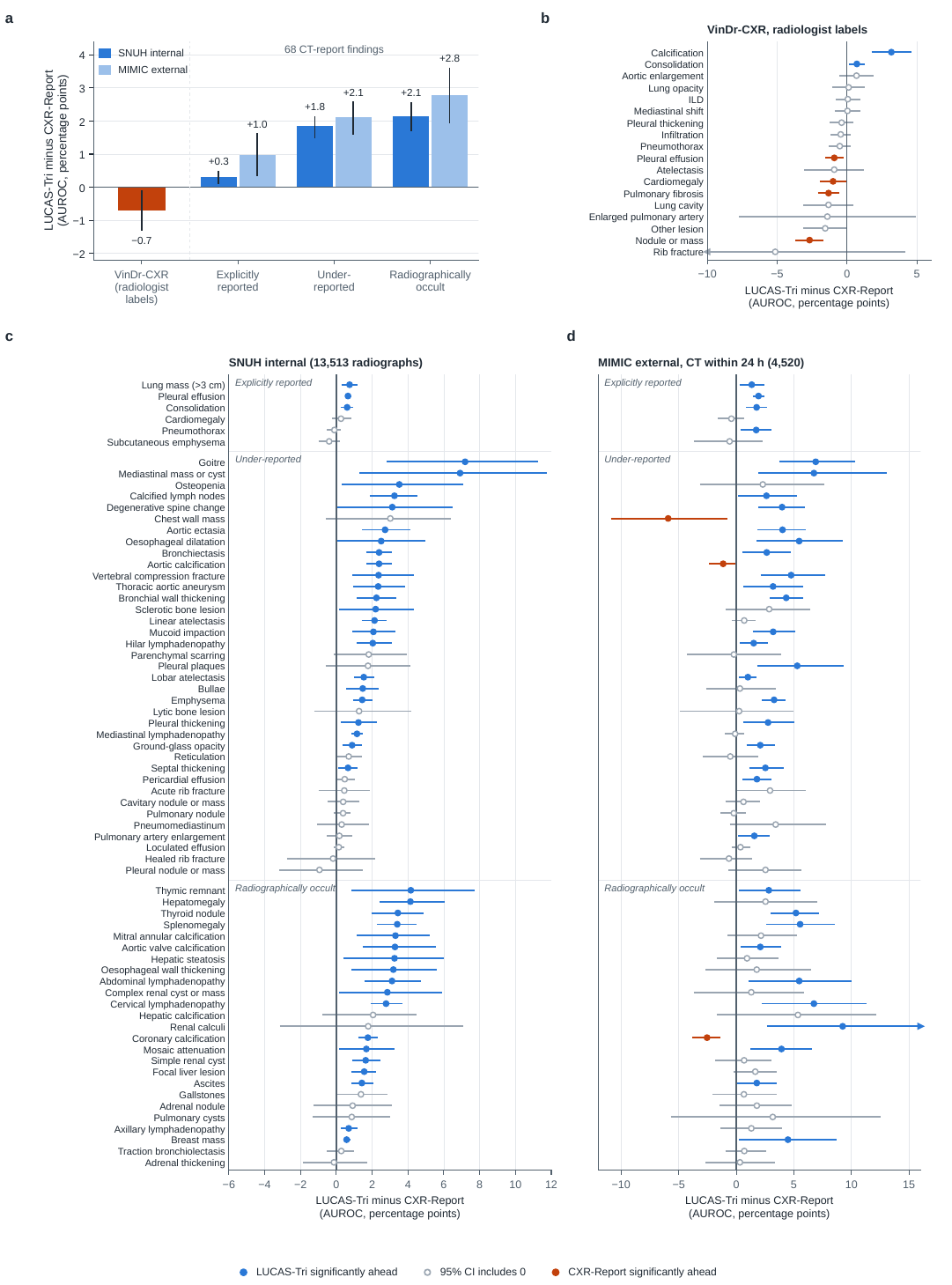}
\caption{\textbf{LUCAS-Tri gains on CT-report findings that radiograph reports rarely name.}
\textbf{a}, Mean AUROC difference, LUCAS-Tri minus CXR-Report, by radiograph report tier (6 explicitly reported, 37 under-reported, 25 radiographically occult), in SNUH internal test radiographs with CT within 1 day ($13,513$) and external MIMIC radiographs with CT within 24 hours ($4,520$), and in VinDr-CXR, the reader-labelled reference ($3,000$ radiographs; 18 findings). LUCAS-Tri ranked above CXR-Report on 63 of 68 findings at SNUH (44 significantly; none significantly below) and 58 in MIMIC (34 significantly; 3 significantly below, red in \textbf{d}).
\textbf{b}, VinDr-CXR findings ordered by difference.
\textbf{c},\textbf{d}, All 68 findings at SNUH (\textbf{c}) and MIMIC (\textbf{d}; SNUH rules applied unchanged), grouped by tier and ordered by SNUH difference.
Points and bars, three-seed means; error bars and lines, paired 95\% patient-bootstrap CIs (\textbf{b}, from per-seed bootstrap standard errors); arrows, CIs beyond axes. Per-finding positives, AUROC and AUPRC per model and radiograph report capture rates, Source Data. ILD, interstitial lung disease.}
\label{fig:ed_visibility}
\end{figure}

\begin{figure}[p]
\centering
\includegraphics[width=\linewidth]{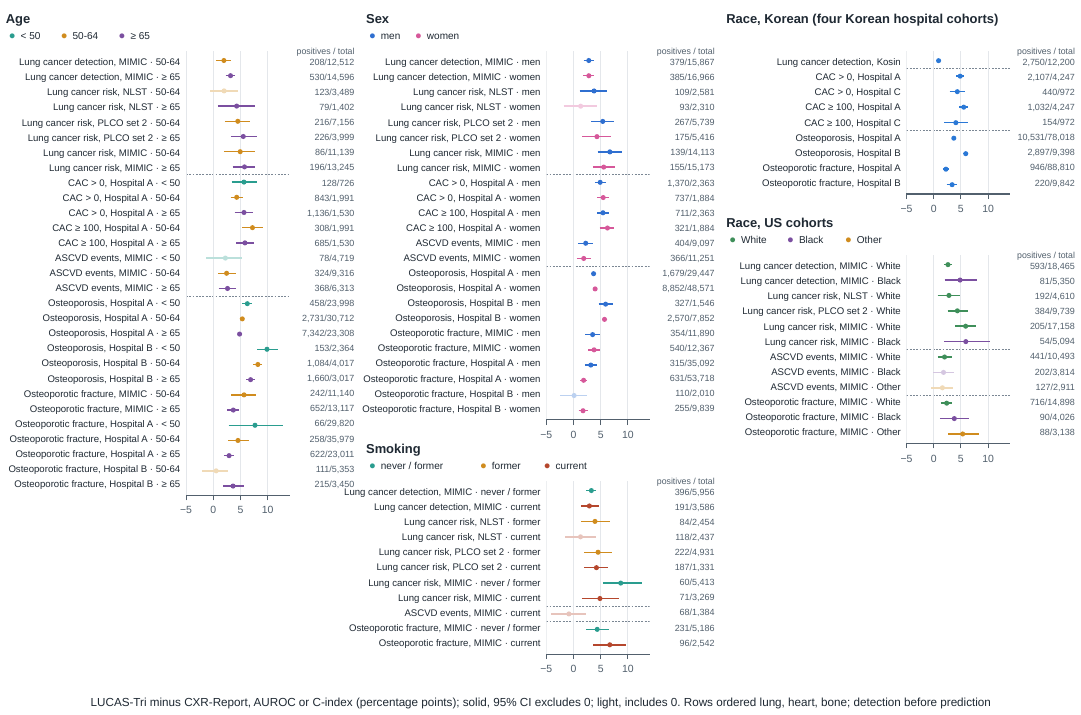}
\caption{\textbf{The advantage of CT supervision holds across age, sex, race and smoking.}
Paired difference, LUCAS-Tri minus CXR-Report, in AUROC or $C$-index (percentage points) with 95\% patient-bootstrap CIs, in the 76 pre-specified external subgroups with at least 50 events (primary metric; Supplementary Data~2) and, for race, in Korean patients of the four Korean hospital cohorts (9 external comparisons, cohort level, as in Fig.~\ref{fig:benchmark}; Kosin site-run). Coronary artery calcium (CAC) subgroups are shown at Agatston score $>0$ and $\geq 100$; the $\geq 100$ stratum under 50 years (39 positives) is in Supplementary Data~2 only. Hospital B fracture age and sex subgroups include all patients. Right of each panel, positives or events over total patients. Dashed lines separate lung, cardiovascular and skeletal tasks; colours mark the subgroup (key under each panel title), solid when the CI excludes zero and light when it includes zero.}
\label{fig:ed_subgroups}
\end{figure}

\begin{figure}[p]
\centering
\includegraphics[width=\linewidth]{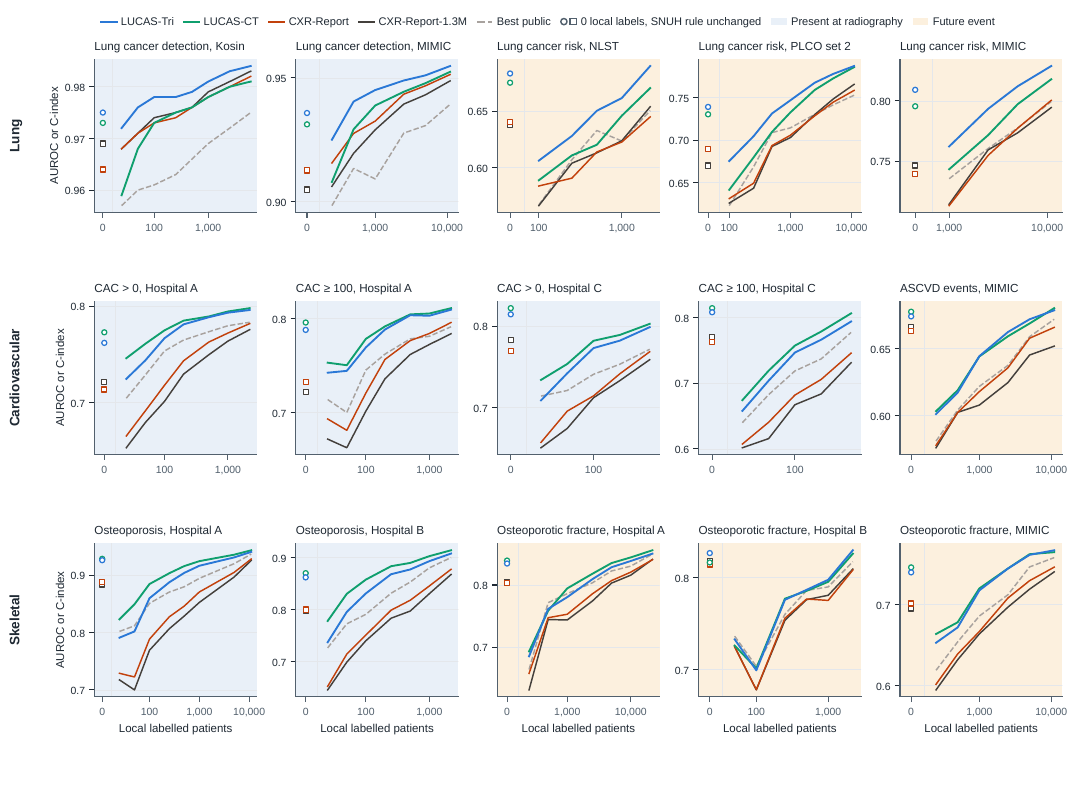}
\caption{\textbf{Local adaptation in every external cohort.}
External AUROC or $C$-index of prediction rules refitted from scratch on prevalence-matched local samples, from the smallest sample size for each task (25 to 1,000 patients) to the full local pool, in the 14 centrally scored adaptation curves and the Kosin site run, five per organ system as in Fig.~\ref{fig:benchmark}a. Lines, means over repeated draws and three training seeds for each trained model; dashed, best of six public models at each sample size; symbols at 0, SNUH prediction rules applied unchanged; every point is scored on the cohort's held-out local test set. Hospital B fracture includes all patients. Test sizes and paired differences, Supplementary Data~3. CAC, coronary artery calcium at Agatston score $>0$ or $\geq 100$.}
\label{fig:ed_adapt_all}
\end{figure}

\clearpage
\section{Supplementary Information}\label{app:si}
\setcounter{table}{0}
\renewcommand{\tablename}{Supplementary Table}
\renewcommand{\thetable}{\arabic{table}}
\renewcommand{\theHtable}{supp.\arabic{table}}
\renewcommand{\theequation}{S\arabic{equation}}
\renewcommand{\theHequation}{supp.\arabic{equation}}
\begingroup
\let\section\subsection
\section{Supplementary Note 1: Pre-specification, training seeds and additional analyses}

\paragraph{Pre-specification and training seeds.} CXR-Report, LUCAS-Report, LUCAS-CT and LUCAS-Tri shared the same $167,427$ training radiographs, augmentations and 20-epoch schedule, and three training seeds (42, 43 and 44), which CXR-Report-1.3M and the nested scaling arms also used. No trained seed was dropped, and all three seeds were scored on every row of Supplementary Table~1. The pre-specified analysis plan fixed the confirmatory family ($H_1$ lung cancer risk, $H_2$ fracture risk (major osteoporotic fracture), $H_{3\text{a-d}}$ coronary artery calcium detection at Agatston score $>0$, $\geq 100$, $>400$ and their mean, $H_4$ osteoporosis detection), the cohorts pooled for each test, the variance and pooling rules and the Holm adjustment (Methods). ASCVD events and internal SNUH rows were pre-specified as secondary.

\paragraph{Analyses beyond the analysis plan.} The following analyses were not part of the frozen plan and did not alter the confirmatory tests ($H_1$-$H_4$): the task-level decomposition of what each teacher contributed (Fig.~3), computed on the stored 1,000 shared paired bootstrap draws (2,000 for coronary artery calcium), with SNUH internal tasks as a sensitivity analysis; a bilingual (English and Korean) mention audit of the $167,427$ paired training CT and radiograph reports and the $1,340,545$ first-visit radiograph reports; the comparison of LUCAS-Tri trained on 10\% of the pairs with CXR-Report trained on all pairs; the image self-supervised public comparators RAD-DINO, EVA-X and CheXFound, scored with the same feature extraction, linear probes and stored bootstrap resamples as the other models and, at Kosin, on the same patients and adaptation split; AUPRC for the seven time-to-event comparisons, and the time-dependent AUROC at the same horizons, scored on the stored per-patient predictions without refitting (Methods); the 68-finding CT-report panel labelled with a public CT-report labeller with its radiograph report tiers, the radiograph report capture rate and the low-dose CT comparison; exclusion of patients with an event or censoring in the first year after the radiograph, as a sensitivity analysis for all seven risk prediction comparisons and as the primary row for Hospital B fracture; and demographic fairness gaps. Low bone mass ($T \le -1.0$) uses a separately fitted binary prediction rule and is reported in the supplementary tables; LUCAS-Tri was significantly ahead of CXR-Report on both of its external comparisons (Supplementary Data~1).

\section{Supplementary Note 2: Training-report mention audit, organ-level ranking and pairing-window ablation}

\paragraph{Bilingual audit of $167,427$ paired training reports.} Across all $167,427$ paired training radiographs ($146,624$ CT studies), affirmative (non-negated) English or Korean mentions in paired CT reports and radiograph reports (findings plus impression) declined steeply from lung to cardiovascular to skeletal findings; ``raw'' denotes unfiltered CT counts. Among lung findings, pulmonary nodule or mass was mentioned in $84,404$ CT reports ($50.4\%$; raw $99,741$, $59.6\%$) versus $14,650$ radiograph reports ($8.8\%$), lung cancer or malignancy in $24,638$ ($14.7\%$; raw $36,854$, $22.0\%$) versus $1,185$ ($0.7\%$) and emphysema in $14,425$ ($8.6\%$) versus $1,575$ ($0.9\%$). Among cardiovascular findings, coronary calcification was mentioned in $5,992$ ($3.6\%$; raw $6,304$, $3.8\%$) versus $1$ ($0.0006\%$; $2$ across $1,340,545$ first-visit radiographs in CXR-Report-1.3M), aortic/vascular calcification in $2,119$ ($1.3\%$) versus $217$ ($0.1\%$) and cardiomegaly in $3,562$ ($2.1\%$) versus $3,410$ ($2.0\%$). Among skeletal findings, vertebral compression fracture was mentioned in $548$ ($0.33\%$) versus $25$ ($0.01\%$) and osteopenia/osteoporosis/low bone mineral density in $41$ ($0.02\%$) versus $29$ ($0.02\%$). Among $3,637$ SNUH training patients with paired DXA ($1,525$ normal, $1,475$ osteopenia, $637$ osteoporosis), $0$ of $637$ osteoporotic patients ($0.0\%$) had low bone mineral density mentioned in either their training CT report or their radiograph report ($11$ [$1.7\%$] had compression fracture mentioned on CT).

\paragraph{Internal organ-level ranking.} The SNUH internal sensitivity analysis weighted each internal comparison equally and used Holm adjustment over 9 adjacent pairs. In these rankings, $\approx$ denotes no significant difference, not evidence of equivalence. Rankings were $\text{LUCAS-Report} \approx \text{LUCAS-Tri} > \text{LUCAS-CT} \approx \text{CXR-Report}$ in lung tasks, $\text{LUCAS-Tri} \approx \text{LUCAS-CT} \approx \text{LUCAS-Report} > \text{CXR-Report}$ in cardiovascular tasks and $\text{LUCAS-CT} \approx \text{LUCAS-Tri} > \text{LUCAS-Report} \approx \text{CXR-Report}$ in skeletal tasks (per-task estimates in Supplementary Data~1), with coronary artery calcium detection at Agatston score $>0$ and $\geq 100$ and the skeletal tasks as osteoporosis detection and fracture risk, as in the external analysis.

\paragraph{Pairing-window ablation.} LUCAS-Report trained on CT reports paired within $\le 7$ calendar days ($200,826$ radiographs; seed 42) instead of 1 day differed from the 1-day model by less than $0.01$ on every endpoint (7-day minus 1-day) except MIMIC lung cancer detection ($+0.033$), Hospital B osteoporosis detection ($+0.025$), MIMIC lung cancer risk ($+0.015$) and Hospital B low bone mass ($+0.012$).

\section{Supplementary Note 3: External cohort harmonisation and site-specific notes}

\paragraph{Screen-film harmonisation in NLST and PLCO.} Baseline radiographs in NLST and PLCO were digitised screen-film captures whose raw pixel polarity and dynamic range differed from direct digital SNUH radiographs. Using a pilot subset without outcome labels before final test scoring, we locked a deterministic lookup matching foreground intensity percentiles to a reference distribution of SNUH radiographs after DICOM header/template polarity verification.

\paragraph{Site-specific notes.} (i) At Hospital C ($n = 972$ PA radiographs paired with quantitative coronary artery calcium scoring), radiographs were supplied by the site at $512 \times 512$ pixels. (ii) In Hospital A osteoporotic fracture ($n = 88,810$, 946 events), the released institutional cohort retained early post-radiograph fracture events and lacked anti-osteoporotic medication censoring. (iii) At Kosin University Gospel Hospital ($12,237$ radiographs from $12,200$ patients; Methods), one of the authors ran every evaluation offline inside the Korean AI-Hub data safe zone using a frozen standalone inference bundle; central investigators never accessed Kosin images or patient-level predictions. These evaluations comprised inference (malignant versus rest, malignant versus normal, and malignant versus benign nodule characterisation) and local linear adaptation ($n_{\text{test}} = 6,100$, $1,375$ cancers).

\section{Supplementary Note 4: Demographic fairness gap analysis}

For age, sex and race/ethnicity subgroups (Supplementary Data~2), we computed $\Delta\text{gap} = \text{gap}_{\text{LUCAS-Tri}} - \text{gap}_{\text{CXR-Report}}$ relative to each attribute's reference group (men, age 50-64 years, White) over 32 centrally scored non-reference comparisons with $\ge 50$ events (9 smaller strata reported descriptively) for the endpoints reported here and 3 Kosin comparisons. Among the 32 central comparisons, 95\% patient-bootstrap CIs excluded zero in favour of the group ($\Delta\text{gap} > 0$) in 2 and against the group ($\Delta\text{gap} < 0$) in 3 (each $\ge -0.013$), with all $|\Delta\text{gap}| \le 0.031$. At Kosin, where the gaps were computed at the site (Supplementary Data~2), $|\Delta\text{gap}| \le 0.012$ across $\ge 50$-event demographic and scanner strata, and the 95\% CI excluded zero only against patients younger than 50 years ($-0.012$, $-0.022$ to $-0.004$). These descriptive differences were small and mixed in direction.

\clearpage
\section{Supplementary Note 5: Additional methods}
These specifications complete the Methods of the main paper.

\paragraph{Radiograph-CT pairing.} By interval between the two examinations, $143,379$ candidate CT studies had a radiograph on the same day, $152,223$ within 1 day ($175,047$ radiographs) and $169,434$ within 7 days ($204,554$ radiographs); the 7-day window was used only in a sensitivity ablation (Supplementary Note~2). The CXR-Report-1.3M radiographs had $314,617$ abnormal and $1,025,928$ normal reports; normal studies were subsampled to $500,000$ per epoch. Verified CT protocols in the archive were $151,616$ low-dose non-contrast, $121,671$ contrast-enhanced and $30,557$ standard-dose non-contrast examinations. Of the radiographs paired within 1 day, $170,202$ had a CT with CT volume teacher features and $168,375$ remained after linking each radiograph to its nearest CT; removing non-chest or blank captures left $167,427$. Their paired CTs were $73,369$ low-dose, $60,088$ contrast-enhanced and $13,167$ standard non-contrast examinations, and $138,291$ ($94.3\%$) were acquired on the day of the radiograph. Blank films and computer-aided detection secondary captures were excluded from the SNUH and Hospital A test sets; other test radiographs were used as supplied after sampled visual checks.

\paragraph{Pre-processing and augmentation.} Each radiograph was converted to three channels, padded to a square with black borders to preserve aspect ratio, bicubically resized to $560 \times 560$ pixels and intensity-normalised. During pretraining, radiographs received random small rotations and shifts and mild brightness and contrast changes, without flips, which would alter laterality.

\paragraph{CT pooler and optimisation.} The radiograph encoder (ViT-B/14) had 12 blocks of width 768 and produced $40 \times 40 = 1,600$ patch tokens per $560 \times 560$-pixel input. During pretraining, the pooler mapped CT volume tokens into a 512-dimensional shared embedding space. The text encoder carried rank-16 LoRA adapters on its attention projections, and its last-token output was linearly projected to 512 dimensions. CT reports were truncated at 384 tokens (median 49 words) and radiograph reports at 256 tokens. Retrieval on validation pairs used recall at 5 for LUCAS-CT (CT volumes) and LUCAS-Tri (CT volumes and CT reports, averaged), and recall at 1 for the report-supervised models (CXR-Report, CXR-Report-1.3M and LUCAS-Report). The CT attention pooler had 4 query slots and 8 heads and was conditioned on verified CT protocol (low-dose, contrast-enhanced or non-contrast). Each run used 48 radiographs on each of five NVIDIA RTX A6000 GPUs (global contrastive batch size 240), bfloat16 mixed precision and the AdamW optimiser (weight decay $0.05$, 5\% linear warmup, cosine decay). Learning rates were $2 \times 10^{-5}$ for the backbone and $1 \times 10^{-4}$ for projection heads, the CT attention pooler and the text LoRA adapters, identical across models.

\paragraph{Public models.} Input sizes and representations of the public models were Ark+\cite{ma2025ark} ($768 \times 768$ input), MedSigLIP\cite{sellergren2026medsiglip} ($448 \times 448$ input; $1,152$-dimensional pooled representation), CLEAR\cite{clearcomparator} ($768$-dimensional projected image representation), RAD-DINO\cite{perezgarcia2025raddino} ($518 \times 518$ input; class token concatenated with the mean patch token, $1,536$ dimensions), EVA-X\cite{yao2025evax} ($224 \times 224$ input; class and mean patch tokens, $1,536$ dimensions) and CheXFound\cite{yang2025chexfound} ($512 \times 512$ input; class and mean patch tokens, $2,048$ dimensions).

\paragraph{Prediction rules and local adaptation.} Inverse regularisation strength was 1.0 except for coronary artery calcium, for which it was selected by 5-fold cross-validation on SNUH training and validation patients. Cox probes were trained by minibatch partial likelihood (weight decay $0.1$, batch $4,096$, 320 passes for lung cancer and fracture); for ASCVD events, weight decay and passes were selected per model on SNUH validation patients. Local adaptation used 10 draws per sample size up to $250$ patients and 5 draws above, and bone-density heads were three-class. Inverse-probability-of-censoring weights accounted for censoring before each horizon; for censoring-weighted AUPRC, labelling any event during follow-up as positive served as a sensitivity analysis. Patients with missing follow-up or none after the radiograph were excluded (NLST 17, PLCO 41; in MIMIC, 2,666 for lung cancer risk, 2,275 for ASCVD events and 3,519 for fracture). Subgroup analyses required at least 50 events per stratum for inferential reporting and used Cochran's $Q$ interaction tests; fairness gaps ($\Delta\text{gap}$) were compared with patient-bootstrap CIs. Low bone mass ($T \le -1.0$) was scored with a separately fitted binary prediction rule and is reported in Supplementary Data~1-3 and Supplementary Table~1. On $7,604$ SNUH low-dose CT test examinations, linear probes on frozen CT volume teacher features, fitted on low-dose training studies, were compared with the radiograph models on the 37 findings with at least 30 low-dose test positives (Supplementary Table~4); EVA-X and CheXFound were not included in this comparison.

\paragraph{Finding labels.} Labels for devices, postoperative status, study quality and residual categories were not counted as findings.

\clearpage
\section{Supplementary Tables}
\noindent Supplementary Tables~1 and 4 are printed in landscape. Complete per-model results are provided as spreadsheets (Supplementary Data 1-3, ancillary files).
\begin{itemize}
  \item \textbf{Supplementary Table 1:} Data efficiency, LUCAS-Tri trained on nested 10\% ($16,777$) and 30\% ($50,273$) subsets, and LUCAS-CT and LUCAS-Report trained on the 10\% subset, of the $167,427$ paired radiographs, against CXR-Report and CXR-Report-1.3M ($1,340,545$ first-visit radiographs).
  \item \textbf{Supplementary Table 2:} How often each LUCAS model ranks ahead across the 15 external clinical comparisons.
  \item \textbf{Supplementary Table 3:} Chest radiographs used to pretrain each encoder.
  \item \textbf{Supplementary Table 4:} Radiograph models against the 3D CT model on $7,604$ identical held-out SNUH low-dose CT studies, by radiograph report tier.
  \item \textbf{Supplementary Table 5:} Characteristics of the development set and every external test set (age, sex, race, positives or events and follow-up).
  \item \textbf{Supplementary Table 6:} LUCAS-Tri against CXR-Report on held-out SNUH test patients for the 7 comparisons that match the external tasks.
  \item \textbf{Supplementary Data 1:} Every model on every endpoint, AUROC or Harrell's $C$-index and AUPRC (three-seed mean and across-seed SD, bootstrap 95\% CIs, paired differences, two-sided $P$ and Benjamini-Hochberg $q$ values), including coronary artery calcium at Agatston score $>400$, the mean of the three thresholds and AUPRC for the seven time-to-event comparisons.
  \item \textbf{Supplementary Data 2:} Pre-specified subgroups (age, sex, race and smoking; strata with $\ge 50$ events, Cochran's $Q$ $P$ values) and demographic fairness gaps.
  \item \textbf{Supplementary Data 3:} Few-label adaptation at external sites, from 25 local patients to the full fitting pool, including the Kosin site run.
\end{itemize}
\clearpage\includepdf[pages=1-3,landscape,pagecommand={\thispagestyle{plain}}]{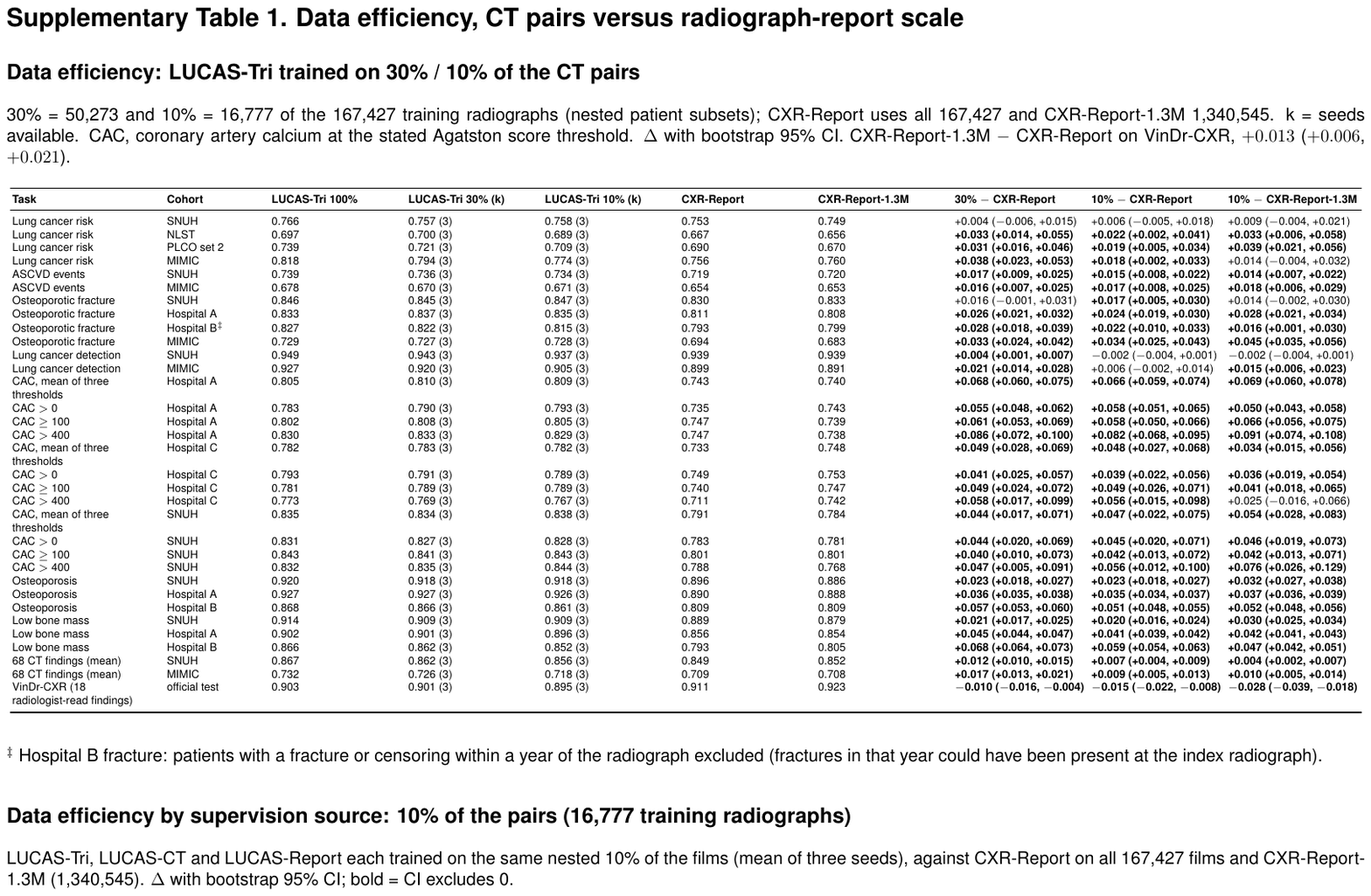}
\begin{table}[p]
\setcounter{table}{1}
\caption{\textbf{How often each LUCAS model ranks ahead across the 15 external clinical comparisons.} \textbf{a}-\textbf{c}, Anchor LUCAS-Tri, LUCAS-CT and LUCAS-Report, each against every other model. Each comparison is one row of Fig.~2a (coronary artery calcium counted separately at Agatston score $>0$ and $\geq 100$ in each cohort). Ahead, three-seed mean of the anchor above the comparator; tied, difference below $0.05$ points. Significantly ahead or behind, paired patient-bootstrap 95\% CI of the difference excludes $0$ (Methods). Kosin reported paired CIs only for LUCAS-Tri against each comparator, so other Kosin pairs enter the ahead count but not the significance counts (denominator 14). Best label/text-supervised public (LUCAS-Tri anchor only), highest of Ark+, MedSigLIP and CLEAR in each row; best image self-supervised public, highest of RAD-DINO, EVA-X and CheXFound; best public, highest of all six; best other radiograph model, highest of these six, CXR-Report and CXR-Report-1.3M. Per-seed columns compare point estimates of the same seed of each model (public models have fixed weights) on the 14 centrally scored comparisons.}
\label{tab:win_counts}
\centering
\scriptsize\setlength{\tabcolsep}{4pt}
\begin{tabular}{@{}lcccccc@{}}
\toprule
 & \multicolumn{3}{c}{Pooled (15 comparisons)} & \multicolumn{3}{c}{Ahead, per seed (14)} \\
\cmidrule(lr){2-4}\cmidrule(l){5-7}
Comparison & Ahead & Sig.\ ahead & Sig.\ behind & 42 & 43 & 44 \\
\midrule
\multicolumn{7}{@{}l}{\textbf{a}\quad Anchor: LUCAS-Tri} \\
\quad vs LUCAS-CT & 6/15 & 2/15 & 5/15 & 6/14 & 7/14 & 7/14 \\
\quad vs LUCAS-Report & 13/15 (2 tied) & 10/15 & 0/15 & 13/14 & 14/14 & 12/14 \\
\quad vs CXR-Report & 15/15 & 15/15 & 0/15 & 14/14 & 14/14 & 14/14 \\
\quad vs CXR-Report-1.3M & 15/15 & 15/15 & 0/15 & 14/14 & 14/14 & 14/14 \\
\quad vs Ark+ & 15/15 & 15/15 & 0/15 & 14/14 & 14/14 & 14/14 \\
\quad vs MedSigLIP & 15/15 & 14/15 & 0/15 & 14/14 & 14/14 & 14/14 \\
\quad vs CLEAR & 15/15 & 15/15 & 0/15 & 14/14 & 14/14 & 14/14 \\
\quad vs RAD-DINO & 15/15 & 13/15 & 0/15 & 14/14 & 13/14 & 14/14 \\
\quad vs EVA-X & 15/15 & 13/15 & 0/15 & 14/14 & 13/14 & 14/14 \\
\quad vs CheXFound & 15/15 & 14/15 & 0/15 & 14/14 & 14/14 & 14/14 \\
\quad vs best label/text-supervised public & 15/15 & 14/15 & 0/15 & 14/14 & 14/14 & 14/14 \\
\quad vs best image self-supervised public & 15/15 & 13/15 & 0/15 & 14/14 & 13/14 & 14/14 \\
\quad vs best public & 15/15 & 13/15 & 0/15 & 14/14 & 13/14 & 14/14 \\
\quad vs best other radiograph model & 15/15 & 13/15 & 0/15 & 14/14 & 13/14 & 14/14 \\
\midrule
\multicolumn{7}{@{}l}{\textbf{b}\quad Anchor: LUCAS-CT} \\
\quad vs LUCAS-Tri & 9/15 & 5/15 & 2/15 & 8/14 & 7/14 & 7/14 \\
\quad vs LUCAS-Report & 13/15 & 9/14 & 0/14 & 12/14 & 12/14 & 11/14 \\
\quad vs CXR-Report & 15/15 & 13/14 & 0/14 & 14/14 & 14/14 & 13/14 \\
\quad vs CXR-Report-1.3M & 15/15 & 13/14 & 0/14 & 14/14 & 14/14 & 13/14 \\
\quad vs Ark+ & 15/15 & 12/14 & 0/14 & 14/14 & 14/14 & 13/14 \\
\quad vs MedSigLIP & 15/15 & 12/14 & 0/14 & 14/14 & 14/14 & 13/14 \\
\quad vs CLEAR & 15/15 & 14/14 & 0/14 & 14/14 & 14/14 & 14/14 \\
\quad vs RAD-DINO & 15/15 & 13/14 & 0/14 & 14/14 & 14/14 & 13/14 \\
\quad vs EVA-X & 14/15 & 13/14 & 0/14 & 14/14 & 14/14 & 13/14 \\
\quad vs CheXFound & 15/15 & 13/14 & 0/14 & 14/14 & 14/14 & 13/14 \\
\quad vs best public & 14/15 & 11/14 & 0/14 & 14/14 & 14/14 & 13/14 \\
\quad vs best other radiograph model & 14/15 & 11/14 & 0/14 & 14/14 & 14/14 & 13/14 \\
\midrule
\multicolumn{7}{@{}l}{\textbf{c}\quad Anchor: LUCAS-Report} \\
\quad vs LUCAS-Tri & 0/15 (2 tied) & 0/15 & 10/15 & 1/14 & 0/14 & 2/14 \\
\quad vs LUCAS-CT & 2/15 & 0/14 & 9/14 & 2/14 & 2/14 & 3/14 \\
\quad vs CXR-Report & 15/15 & 12/14 & 0/14 & 12/14 & 14/14 & 11/14 \\
\quad vs CXR-Report-1.3M & 15/15 & 13/14 & 0/14 & 13/14 & 14/14 & 13/14 \\
\quad vs Ark+ & 12/15 & 8/14 & 0/14 & 11/14 & 13/14 & 10/14 \\
\quad vs MedSigLIP & 12/15 & 7/14 & 2/14 & 11/14 & 11/14 & 10/14 \\
\quad vs CLEAR & 15/15 & 13/14 & 0/14 & 14/14 & 14/14 & 14/14 \\
\quad vs RAD-DINO & 11/15 & 5/14 & 4/14 & 10/14 & 11/14 & 10/14 \\
\quad vs EVA-X & 12/15 & 7/14 & 2/14 & 11/14 & 12/14 & 10/14 \\
\quad vs CheXFound & 12/15 & 8/14 & 1/14 & 9/14 & 11/14 & 10/14 \\
\quad vs best public & 11/15 & 4/14 & 4/14 & 9/14 & 10/14 & 9/14 \\
\quad vs best other radiograph model & 11/15 & 4/14 & 4/14 & 8/14 & 10/14 & 9/14 \\
\bottomrule
\end{tabular}
\end{table}

\begin{table}[p]
\setcounter{table}{2}
\caption{\textbf{Chest radiographs used to pretrain each encoder.} Counts are as reported in each primary publication or released model card; patient counts are given where reported. No SNUH validation or test patient entered the pretraining of our five models. Public models were evaluated as released (fixed weights); their references are given in the Methods. MIMIC-CXR contributes to every public model, so their MIMIC scores are not independent external tests; Ark+ was also pretrained with VinDr-CXR.}
\label{tab:pretrain_data}
\centering
\scriptsize\setlength{\tabcolsep}{4pt}
\begin{tabular}{@{}>{\raggedright\arraybackslash}p{2.3cm}>{\raggedright\arraybackslash}p{3.0cm}>{\raggedright\arraybackslash}p{2.3cm}>{\raggedright\arraybackslash}p{4.6cm}@{}}
\toprule
Model & Supervision & Radiographs & Sources \\
\midrule
\multicolumn{4}{@{}l}{\textbf{Matched models (this study)}} \\
CXR-Report & Radiograph report & 167,427 & SNUH, paired with a chest CT within a 1-day interval \\
LUCAS-Report & CT report & 167,427 & Same radiographs \\
LUCAS-CT & CT volume & 167,427 & Same radiographs \\
LUCAS-Tri & CT volume and CT report & 167,427 & Same radiographs \\
CXR-Report-1.3M & Radiograph report & 1,340,545 (1,338,786 patients) & SNUH, all first-visit frontal radiographs of training patients \\
\midrule
\multicolumn{4}{@{}l}{\textbf{Public, label- or text-supervised}} \\
Ark+ & Expert labels from six datasets & 704,363 & MIMIC-CXR, CheXpert, ChestX-ray14, RSNA Pneumonia, VinDr-CXR, Shenzhen \\
MedSigLIP & Image-text contrastive & 231,483 & MIMIC-CXR (radiographs with reports), trained jointly with other medical imaging modalities \\
CLEAR & Image-report contrastive & 873,342 pairs (239,391 patients) & MIMIC-CXR, CheXpert-Plus, ReXGradient \\
\midrule
\multicolumn{4}{@{}l}{\textbf{Public, image self-supervised}} \\
RAD-DINO & Self-distillation & 882,775 & MIMIC-CXR, CheXpert, ChestX-ray14, PadChest, BRAX \\
EVA-X & Masked image modelling (targets from an image-text tokeniser) & $>$520,000 (exact count not reported) & ChestX-ray14, CheXpert, MIMIC-CXR (frontal) \\
CheXFound & Self-distillation & 987,733 & MIMIC-CXR, CheXpert, PadChest, ChestX-ray14, BRAX and seven further public datasets \\
\bottomrule
\end{tabular}
\end{table}

\clearpage\includepdf[pages=4-7,landscape,pagecommand={\thispagestyle{plain}}]{figures/supp_tables_1_4.pdf}
\begin{table}[p]
\setcounter{table}{4}
\renewcommand{\baselinestretch}{1.0}\selectfont
\caption{\textbf{Characteristics of the development set and the external test sets.} One radiograph per patient in every test set. Positives or events, patients with the endpoint (\%); for coronary artery calcium, Agatston score $>0$ / $\geq 100$. Follow-up, median (interquartile range, IQR) years from the radiograph to the event or censoring; for fracture at Hospital B, from 1 year after the radiograph. Race, \% of patients with recorded race (US cohorts); patients in South Korea are Korean. n/a, not available; -, not applicable.}
\label{tab:characteristics}
\centering
\scriptsize\setlength{\tabcolsep}{1.8pt}
\begin{tabular}{@{}>{\raggedright\arraybackslash}p{2.25cm}>{\raggedright\arraybackslash}p{3.00cm}r>{\raggedright\arraybackslash}p{2.10cm}r>{\raggedright\arraybackslash}p{2.17cm}>{\raggedright\arraybackslash}p{2.62cm}>{\raggedright\arraybackslash}p{2.55cm}@{}}
\toprule
Cohort & Task & Patients & Age, median (IQR) & Women, \% & Race, \% & Positives or events (\%) & Follow-up, years \\
\midrule
\multicolumn{8}{@{}l}{\textbf{Development (SNUH)}} \\
SNUH & Pretraining (radiographs, not patients) & 167,427 & 57 (47-67) & 44.8 & Korean & - & - \\
\multicolumn{8}{@{}l}{\textbf{External test sets}} \\
NLST & Lung cancer risk & 5,150 & 61 (57-65) & 47.2 & White 94, Black 4 & 207 (4.0) & 6.5 (6.1-6.8) \\
PLCO set 2 & Lung cancer risk & 11,155 & 62 (58-67) & 48.6 & White 87, Black 6 & 442 (4.0) & 11.7 (10.0-13.4) \\
MIMIC & Lung cancer detection & 32,833 & 62 (53-73) & 51.7 & White 56, Black 16 & 764 (2.3) & - \\
MIMIC & Lung cancer risk & 29,286 & 63 (53-73) & 51.8 & White 59, Black 17 & 294 (1.0) & 1.9 (0.6-4.5) \\
MIMIC & ASCVD event risk & 20,348 & 58 (50-67) & 55.3 & White 61, Black 22 & 770 (3.8) & 1.7 (0.5-4.2) \\
MIMIC & Fracture risk & 24,257 & 66 (58-75) & 51.0 & White 68, Black 18 & 894 (3.7) & 1.8 (0.6-4.3) \\
Kosin & Lung cancer detection & 12,200 & n/a & 37.7 & Korean & 2,750 (22.5) & - \\
Hospital A & Coronary artery calcium detection & 4,247 & 60 (53-68) & 44.4 & Korean & 2,107 / 1,032 & - \\
Hospital A & Osteoporosis detection & 78,018 & 57 (48-67) & 62.3 & Korean & 10,531 (13.5) & - \\
Hospital A & Fracture risk & 88,810 & 55 (47-65) & 60.5 & Korean & 946 (1.1) & 3.0 (0.7-6.8) \\
Hospital B & Osteoporosis detection & 9,398 & 58 (50-68) & 83.5 & Korean & 2,897 (30.8) & - \\
Hospital B & Fracture risk, first year excluded & 9,842 & 56 (48-64) & 82.6 & Korean & 220 (2.2) & 6.6 (3.9-8.8) \\
Hospital C & Coronary artery calcium detection & 972 & 57 (49-64) & 34.0 & Korean & 440 / 154 & - \\
\bottomrule
\end{tabular}
\par\smallskip\raggedright\scriptsize SNUH, pretraining: age recorded for 165,666, sex for 167,359. NLST, lung cancer risk: age recorded for 4,891; sex recorded for 4,891. Kosin, lung cancer detection: case-control set scored inside the data safe zone; age was returned only as aggregate strata ($<$50, 50-64 and $\geq$65 years: 3,670, 4,833 and 3,516 of 12,019 with recorded age) and sex for 12,177 (Supplementary Data~2).
\end{table}

\begin{table}[p]
\setcounter{table}{5}
\renewcommand{\baselinestretch}{1.0}\selectfont
\caption{\textbf{LUCAS-Tri against CXR-Report on held-out SNUH test patients.} Test patients were never used for pretraining or for fitting prediction rules; one radiograph per patient. Three-seed means; differences, LUCAS-Tri minus CXR-Report, with paired patient-bootstrap 95\% CIs; bold, CI excluding zero. Coronary artery calcium uses the internal calcium test set after removal of patients shared with training. AUPRC difference is given for detection tasks.}
\label{tab:internal}
\centering
\scriptsize\setlength{\tabcolsep}{1.2pt}
\begin{tabular}{@{}>{\raggedright\arraybackslash}p{3.30cm}>{\raggedright\arraybackslash}p{2.55cm}lcc>{\raggedright\arraybackslash}p{3.82cm}>{\raggedright\arraybackslash}p{3.15cm}@{}}
\toprule
Task & Patients / positives & Metric & LUCAS-Tri & CXR-Report & Difference  (95\% CI) & AUPRC difference \\
\midrule
\multicolumn{7}{@{}l}{\textbf{Detection tasks}} \\
Lung cancer detection & 21,357 / 1,468 & AUROC & 0.949 & 0.939 & {\boldmath\bfseries $+0.010$} {\boldmath\bfseries  ($+0.007$, $+0.012$)} & $+0.044$  ($+0.032$, $+0.056$) \\
Coronary artery calcium detection, Agatston $>0$ & 278 / 118 & AUROC & 0.831 & 0.783 & {\boldmath\bfseries $+0.048$} {\boldmath\bfseries  ($+0.024$, $+0.073$)} & $+0.067$  ($+0.025$, $+0.111$) \\
Coronary artery calcium detection, Agatston $\geq 100$ & 278 / 75 & AUROC & 0.843 & 0.801 & {\boldmath\bfseries $+0.041$} {\boldmath\bfseries  ($+0.012$, $+0.074$)} & $+0.052$  ($-0.002$, $+0.109$) \\
Osteoporosis detection & 5,261 / 810 & AUROC & 0.920 & 0.896 & {\boldmath\bfseries $+0.025$} {\boldmath\bfseries  ($+0.019$, $+0.030$)} & $+0.058$  ($+0.041$, $+0.075$) \\
\multicolumn{7}{@{}l}{\textbf{Risk prediction tasks}} \\
Lung cancer risk & 19,595 / 319 & $C$ & 0.766 & 0.753 & $+0.013$  ($-0.001$, $+0.028$) & - \\
ASCVD event risk & 31,925 / 689 & $C$ & 0.739 & 0.719 & {\boldmath\bfseries $+0.020$} {\boldmath\bfseries  ($+0.012$, $+0.028$)} & - \\
Fracture risk & 4,052 / 109 & $C$ & 0.846 & 0.830 & $+0.016$  ($-0.002$, $+0.033$) & - \\
\bottomrule
\end{tabular}
\end{table}

\endgroup
\end{document}